%% file: main.tex
\documentclass{article} 
\usepackage{iclr2027_conference,times}

\input{math_commands.tex}

\usepackage{hyperref}
\usepackage{url}
\usepackage{graphicx}
\usepackage{makecell}
\usepackage{multirow}
\usepackage{subcaption}
\usepackage{amsmath,amssymb,amsthm,bm}
\usepackage{booktabs}
\usepackage{algorithm}
\usepackage{algpseudocode}
\usepackage{xcolor}
\definecolor{oursblue}{HTML}{1F5AA6}
\definecolor{isoorange}{HTML}{B45309}

\title{Anisotropic Stochasticity for Inference-Time Scaling of Flow Models}

\author{
Yeonwoo Cha ~~ Yunseo Park ~~ Seunghoon Hong\\
~KAIST\\
~{\footnotesize \texttt{\{ckdusdn03, yunseopark, seunghoon.hong\}@kaist.ac.kr}}
}

\usepackage{wrapfig}

\newcommand{\ys}[1]{}
\newtheorem{proposition}{Proposition}

\newtheorem{theorem}{Theorem}

\newtheorem{definition}{Definition}

\iclrfinalcopy 
\begin{document}

\maketitle

\begin{abstract}

Inference-time reward alignment explores multiple candidates during generation and favors those with higher intermediate rewards.
Since flow models generate samples deterministically, such exploration relies on marginal-preserving stochastic differential equations (SDEs), which let duplicated candidates branch from a shared intermediate state into distinct trajectories.
Prior works add Gaussian noise with equal variance across all dimensions, but much of this isotropic noise falls on directions that barely change the final generated sample.
We analyze how such perturbations translate into variation among the predicted endpoints, explaining why isotropic noise can lead to inefficient exploration.
Building on this analysis, we propose an anisotropic stochastic transition framework formulated as an SDE that preserves the original flow marginals.
Our framework shapes the noise with the posterior covariance of the current state, allocating more noise to directions where perturbations change the final generated sample more.
We further show that the drift adjustment required to preserve the original marginals reduces to an acceleration of the flow.
Experiments on text-to-image reward alignment and offline-RL demonstrate improved reward--compute trade-offs, even after accounting for the additional computational overhead.
The official implementation is available at \url{https://github.com/yeonwoo378/aniso-sde-scaling}.
\end{abstract}

\input{intro}

\input{background}

\input{motivation}
\input{method}

\input{related_work}

\input{experiment}

\input{analysis}

\input{conclusion}

\clearpage





\bibliography{iclr2027_conference}
\bibliographystyle{iclr2027_conference}

\appendix
\input{appendix}

\end{document}

%% file: math_commands.tex
\usepackage{amsmath,amsfonts,bm}

\def\eqref#1{equation~\ref{#1}}

\def\1{\bm{1}}

\DeclareMathAlphabet{\mathsfit}{\encodingdefault}{\sfdefault}{m}{sl}
\SetMathAlphabet{\mathsfit}{bold}{\encodingdefault}{\sfdefault}{bx}{n}



%% file: intro.tex
\vspace{-3pt}
\section{Introduction}
\vspace{-4pt}

Flow models~\citep{lipman2023flowmatching, esser2024sd3} have become a powerful framework for high-fidelity generation across diverse modalities.
Beyond generating realistic samples, these models often need to be steered toward human preferences or task-specific objectives.
Inference-time reward alignment~\citep{uehara2025rewardAlign, jain2025dts} achieves it by using additional test-time computation to guide generation toward higher-reward outputs, without updating model parameters.

A widely used framework to spend this additional computation is Sequential Monte Carlo (SMC)~\citep{singhal2025fksteer, kim2025das, pani2025tdiscreteMonteCarlo}.
SMC evolves multiple candidate samples, called particles, in parallel and evaluates their rewards at intermediate steps.
Since this requires only reward evaluations, SMC can be applied to non-differentiable, black-box rewards~\citep{singhal2025fksteer}.
As generation proceeds, SMC duplicates high-reward particles and discards less promising ones, directing more computation toward promising candidates.




For these copies to explore different outcomes, the transition must be stochastic, allowing them to follow different paths from the same intermediate state.
In flow-based models, however, the dynamics are formulated by a deterministic ODE, which defines a unique trajectory from each state. As a result, copies of the same particle evolve identically.
To enable branching, the ODE can be replaced with a marginal-preserving SDE~\citep{albergo2025stochasticInterpolant, kim2025rbf}, allowing copies of the same particle to explore different trajectories.
The resulting dynamics generate stochastic proposals from a shared state while preserving the original flow marginals.

\begin{figure}[!t]
  \centering
    \includegraphics[width=0.87\linewidth]{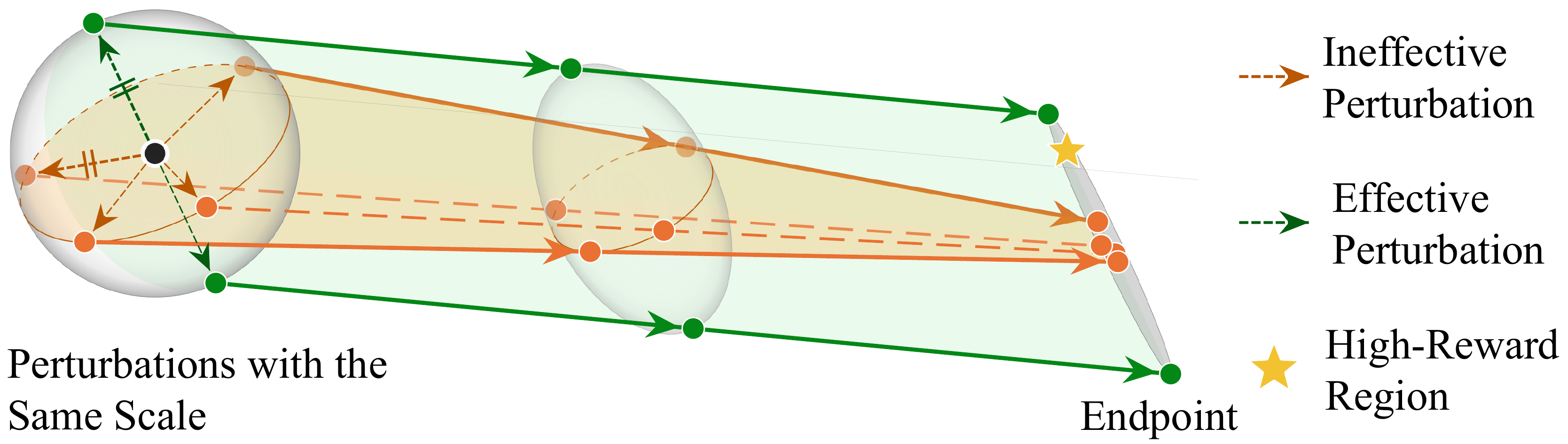}

  \vspace{-2pt}
  \caption{\textbf{Perturbation direction matters for endpoint exploration in flow models.} At an intermediate generation step, some perturbations substantially change the predicted endpoint (green), while other perturbations with the same scale barely change it (orange). 
For reward alignment, the green ones are more useful since they yield distinct candidates and let the search explore a wider range of outcomes. 
We therefore allocate more noise to directions that strongly affect
the endpoint.
  }
  \vspace{-6pt}
  \label{fig:overview}
\end{figure}

A common choice for this stochasticity is adding \textit{isotropic noise}, implemented by simply adding scaled standard Gaussian noise.
However, not every direction of perturbation matters equally: perturbing an intermediate state along some directions noticeably changes the final sample, while perturbing it along others leaves the final sample nearly unchanged as illustrated in Fig.~\ref{fig:overview}.
We find that isotropic noise ignores this directional dependence and allocates much of its perturbation variance to the latter directions.
Consequently, perturbed copies of the same particle can still lead to nearly identical final samples, limiting exploration of potentially higher-reward regions.
This raises a question that remains comparatively less explored: under a fixed noise scale, how should stochasticity be allocated across directions so that the copies lead to more diverse final samples effectively?

We address this question by introducing covariance-shaped stochastic transition kernel. 
In linear flow matching with Gaussian prior, the posterior covariance is proportional to the endpoint-prediction Jacobian, motivating noise allocation according to endpoint sensitivity.
We show that this allocation increases the leading order term of endpoint prediction variance substantially relative to isotropic noise, under a matched perturbation scale.
We further derive a marginal-preserving SDE whose drift correction simplifies to a flow acceleration term, develop a practical sampler using the pretrained velocity field, and apply it to inference-time search for reward alignment.


In summary, our main contributions are as follows:
\textbf{(1)}
We analyze how stochastic perturbations affect endpoint predictions, explaining why isotropic noise can lead to inefficient exploration.
\textbf{(2)}
We propose an anisotropic stochastic kernel shaped by the posterior covariance to address this inefficiency. This kernel increases endpoint variance while preserving the original flow marginals.
\textbf{(3)}
We implement these transitions within an SMC procedure and demonstrate improved empirical reward–compute trade-offs on the evaluated text-to-image generation and offline-RL tasks.


%% file: background.tex
\vspace{-3pt}
\section{Preliminaries}
\vspace{-5pt}

\subsection{Marginal-Preserving SDEs in Flow Models}
\label{sec:pre_sde}
\vspace{-3pt}

Flow matching~\citep{lipman2023flowmatching} learns a time-dependent velocity field that transports a simple prior $p_0=\mathcal N(0,I)$ to the data distribution $p_1=p_{\mathrm{data}}$.
We consider the linear interpolant
\begin{equation}
    x_t=(1-t)x_0+t x_1,
    \qquad
    x_0\sim p_0,\quad x_1\sim p_1.
\end{equation}
Let $p_t$ denote its marginal density.
The corresponding marginal velocity
$u_t(x_t)=\mathbb E\left[ x_1-x_0\mid x_t\right]$,
generates the marginals through the deterministic ODE
\begin{equation}
    dx_t=u_t(x_t)\,dt.
    \label{eq:ode}
\end{equation}
SDE sampling~\citep{song2021scorematching, albergo2025stochasticInterpolant} aims to preserve the same marginals as the ODE in Eq.~\ref{eq:ode} while allowing individual trajectories to vary.
For a positive semidefinite matrix $A_t(\cdot)$ and a scalar noise schedule $g_t\geq0$, a marginal-preserving SDE is
\begin{equation}
    dx_t
    =
    \biggl[
        u_t(x_t)
        +
        \underbrace{
            \frac{g_t^2}{2}
            \left(
                \nabla\cdot A_t(x_t)
                +A_t(x_t)\nabla\log p_t(x_t)
            \right)
        }_{\text{drift correction}}
    \biggr]dt
    +\underbrace{g_t A_t(x_t)^{1/2}\,dW_t}_{\text{stochasticity}}.
    \label{eq:general_sde}
\end{equation}
Here, $W_t$ is standard Brownian motion.
The stochasticity term lets trajectories from the same state follow different paths, while the drift correction compensates for the resulting change in probability density.
Together, they preserve the ODE marginals $p_t$ under suitable regularity.


A common choice is $A_t(\cdot):=I$, yielding \textbf{isotropic noise} and the drift correction $\frac{g_t^2}{2}\nabla\log p_t$~\citep{kim2025rbf}.
For the Gaussian linear interpolant, the score is directly computable from the marginal velocity field by $\nabla_{x_t} \log p_t(x_t) = (t u_t(x_t) - x_t)/(1-t)$.

\subsection{Posterior Mean and Covariance in Flow Matching}
\label{sec:pre_posterior}
\vspace{-5pt}
For a given intermediate state $x_t$, the linear interpolant defines a posterior distribution over data endpoints $x_1$.
Its posterior mean serves as an {\bf endpoint prediction}:
\begin{equation}
    m_{1|t}(x_t)
    :=
    \mathbb E[x_1\mid x_t]
    =
    x_t+(1-t)u_t(x_t).
    \label{eq:posterior_mean}
\end{equation}
The posterior covariance describes the uncertainty around this prediction and how it varies across directions:
\begin{equation}
    \Sigma_{1|t}(x_t)
    :=
    \operatorname{Cov}(x_1\mid x_t)
    =
    \mathbb E\left[
        (x_1-m_{1|t}(x_t))
        (x_1-m_{1|t}(x_t))^\top
        \mid x_t
    \right].
    \label{eq:cov_def}
\end{equation}
For an independent standard Gaussian source $x_0\sim\mathcal N(0,I)$ and $t\in(0,1)$, this covariance is related to the end-point prediction Jacobian by~\citep{cha2026fds,schioppa2026covarianceSampling}
\begin{equation}
    \Sigma_{1|t}(x_t)
    =
    \frac{(1-t)^2}{t}J_m(x_t)
    =
    \frac{(1-t)^2}{t}
    \left[I+(1-t)J_{x_t}u_t(x_t)\right].
    \label{eq:cov_jac}
\end{equation}
where $J_m(x_t):=J_{x_t}m_{1|t}(x_t)$ is the endpoint-prediction
Jacobian and $J_{x_t}$ denotes the Jacobian with respect to the state $x_t$.
The second equality follows by differentiating
Eq.~\ref{eq:posterior_mean}.
Although these identities (Eq.~\ref{eq:posterior_mean} and \ref{eq:cov_jac}) hold for the exact marginal velocity $u_t$, in practice we can substitute this with the learned velocity $u_\theta\approx u_t$, yielding estimates of both posterior moments at inference-time.

\vspace{-4pt}
\subsection{SMC-based Inference-Time Reward Alignment}
\vspace{-5pt}
Inference-time reward alignment~\citep{uehara2025rewardAlign, singhal2025fksteer} steers generation toward high-reward outputs without updating model parameters.
For a reward function $r:\mathbb R^d\to\mathbb R$ and
alignment strength $\beta\ge0$, 
the common objective is to sample from the reward-tilted distribution
\begin{equation}
    \pi_\beta(x)
    =
    Z_\beta^{-1}p_1(x)\exp\!\left(\beta r(x)\right),
    \qquad
    Z_\beta
    :=
    \int_{\mathbb R^d}
    p_1(x)\exp\!\left(\beta r(x)\right)\,dx,
    \label{eq:reward_tilted}
\end{equation}
where we assume $Z_\beta<\infty$~\citep{kim2025das}.

Sequential Monte Carlo (SMC)~\citep{singhal2025fksteer, pani2025tdiscreteMonteCarlo} approximates this target using $N$ weighted particles $\{x_t^{(i)}\}_{i=1}^{N}$.
At an intermediate time $t$, the reward $r(m_{1|t}(x_t))$ of each particle's predicted endpoint (Eq.~\ref{eq:posterior_mean}) serves as a proxy for its terminal reward and informs the weight updates.
When the weights concentrate, adaptive resampling draws parents with replacement according to their weights.
Higher-weight particles are more likely to have multiple offspring, directing the fixed particle budget toward promising candidates.

Copies of the same parent would follow identical trajectories under the ODE in Eq.~\ref{eq:ode}.
We therefore use stochastic transitions to generate different continuations, a step called \emph{branching}.
Applying Euler--Maruyama discretization~\citep{higham2001sde} to the marginal-preserving SDE in Eq.~\ref{eq:general_sde} gives
\begin{equation}
\begin{aligned}
    x_{t+h}
    ={}& x_t + h u_t(x_t)
    + \frac{h g_t^2}{2}
    \left(
        \nabla \cdot A_t(x_t)
        + A_t(x_t)\nabla \log p_t(x_t)
    \right) + g_t \sqrt{h}\, A_t(x_t)^{1/2}\epsilon,
\end{aligned}
\label{eq:discretized_sde_general}
\end{equation}
where $h$ is the step size in Eq.~\ref{eq:general_sde}.
Each offspring uses an independent draw of $\epsilon\sim \mathcal N(0, I)$ to generate a candidate branch from its parent~\citep{li2025svdd, kim2025das}.
Together, the base SDE preserves the flow marginals, while weighting and resampling favor high-reward candidates.
For completeness, we leave the full SMC procedure in App.~\ref{app:smc}.

%% file: motivation.tex
\vspace{-2pt}
\section{Understanding Isotropic Stochasticity}

\vspace{-5pt}
SMC-based reward alignment adopts stochastic transitions to generate diverse endpoint candidates from the same intermediate state to explore high-reward regions.
In this section, we study how stochastic perturbations of an intermediate state $x_t$ translate into variation in its endpoint predictions $m_{1|t}(x_t)$.
We first address the empirical limitations of conventional stochastic proposals with isotropic noise in Sec.~\ref{sec:iso_limitation}, then formally analyze the resulting endpoint prediction variance in Sec.~\ref{sec:endpoint_variance_analysis} to explain why isotropic stochasticity can be ineffective.

\vspace{-6pt}
\subsection{Limitation of Isotropic Exploration} \label{sec:iso_limitation}
\vspace{-5pt}
Effective SMC-based search requires candidates that offer meaningful alternatives for reward-based selection, consistent with prior work~\citep{kim2025rbf, holderrieth2026diamondmap} emphasizing the value of exploring diverse outcomes.
However, even when stochastic transitions from a shared state $x_t$ produce diverse intermediate states $x_{t+h}$, their endpoint predictions $m_{1|t+h}(x_{t+h})$ can remain nearly identical, also illustrated in Fig.~\ref{fig:overview}.

\begin{wrapfigure}{r}{0.5\textwidth}
    \vspace{-0.5pt}
    \includegraphics[width=0.99\linewidth]{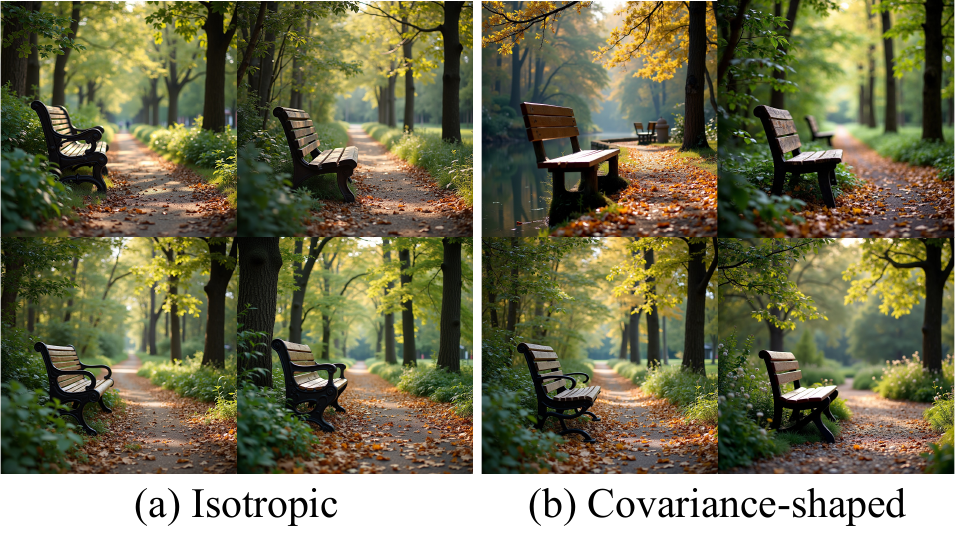}
    \vspace{-8pt}
  \caption{
\textbf{Candidates branched from a shared state.}
Final samples obtained from the same intermediate state $x_t$
using one stochastic transition with (a) isotropic or
(b) covariance-shaped noise.
We choose $g_t^{\mathrm{cov}}$ to match the isotropic perturbation norm.
Isotropic transitions yield visually similar samples. 
Prompt: \textit{``a photo of a bench.''}
  }
  \vspace{-22pt}
  \label{fig:diversity_discretization}
\end{wrapfigure}

We observe this issue in practice, as shown in Fig.~\ref{fig:diversity_discretization}(a).
To isolate the effect of a single stochastic transition, we apply one SDE step from a shared intermediate state and solve all remaining steps with the deterministic ODE.
Despite independent perturbations, isotropic proposals yield visually similar candidates, offering few distinct candidates for reward-based selection.
This suggests that isotropic noise may spend much of its perturbation budget on directions that have little effect on the generated output.
Allocating this budget to more influential directions could instead produce greater variation among candidates.
Implementation details of candidate generations and results with varying perturbation norms are provided in App.~\ref{app:detail_final_samples_viz} and Fig.~\ref{fig:diversity_all}.

\vspace{-1pt}
\subsection{Endpoint Variance Analysis}
\label{sec:endpoint_variance_analysis}
\vspace{-4pt}

In this section, we theoretically analyze how a single SDE step diversifies endpoint predictions to further identify effective perturbation directions. 
We approach this question by showing how the noise-shaping matrix $A_t(\cdot)$ affects the variance of candidate predictions branching from the same state $x_t$. 
Each state $x_{t+h}$ sampled using Eq.~\ref{eq:discretized_sde_general} yields an endpoint prediction $m_{1|t+h}(x_{t+h})$, and we quantify the spread of these predictions.

\begin{definition}[Endpoint variance]
\label{def:endpoint_variance}
For a stochastic transition from $x_t$ to $x_{t+h}$, we define the \textbf{\emph{endpoint variance}} as
\[
\mathcal V_h(x_t)
:=
\operatorname{tr}
\operatorname{Cov}\!\left(
m_{1|t+h}(x_{t+h})\mid x_t
\right).
\]
This quantity measures the variation among endpoint predictions induced by branching from the same state.
\end{definition}

Our analysis shows that this endpoint variance $\mathcal V_h(x_t)$ can be approximated using the noise-shaping matrix $A_t$ of the SDE and the Jacobian of the endpoint prediction with respect to the current state.

\begin{theorem}
\label{thrm:endpoint_variance}
Assume that the endpoint predictor $m_{1|t}(\cdot)$ is twice continuously differentiable,
\begin{equation}
\begin{aligned}
\mathcal V_h(x_t) &= \widetilde{\mathcal V}_h(x_t)+o(h),\\
\widetilde{\mathcal V}_h(x_t)
&:= h g_t^2\operatorname{tr}\!\left(
J_{m}(x_t) A_t(x_t)
J_{m}(x_t)^\top\right).
\end{aligned}
\label{eq:approx_enpdoint_var}
\end{equation}
The proof and required assumptions are provided in App.~\ref{app:subsec:endpoint_variance_proof}.
\end{theorem}

\begin{wrapfigure}{r}{0.41\textwidth}
    \centering
    \vspace{-19pt}
    \includegraphics[width=0.9\linewidth]{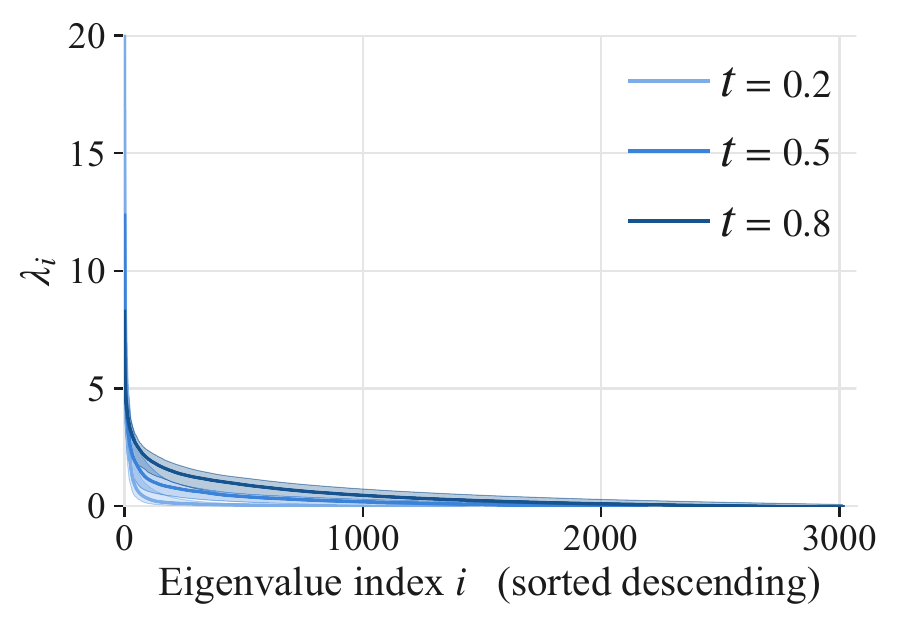}
    \vspace{-7pt}
    \captionof{figure}{Eigenvalue spectra of $J_m(x_t)$ measured across eight different prompts, showing its effectively low-rank structure (details in App.~\ref{app:detail_spectra}).}
    \label{fig:erank}
    \vspace{-19pt}
\end{wrapfigure}

\vspace{-2pt}
We use the approximation $\widetilde {\mathcal V}_h$ in Eq.~\ref{eq:approx_enpdoint_var} to compare the local behavior of different proposals.



Theorem~\ref{thrm:endpoint_variance} shows that endpoint variance $\mathcal V_h$ tends to increase as the noise allocation $A_t(x_t)$ aligns more closely with the directions of $J_m(x_t):=J_{x_t}m_{1|t}(x_t)$.
Intuitively, $J_m(x_t)$ describes how strongly perturbations in each direction affect the predicted endpoint, so allocating a fixed noise budget to more sensitive directions can produce larger endpoint variation.

The spectra in Fig.~\ref{fig:erank} give further evidence of the inefficiency of isotropic perturbations.
The spectra show that the endpoint-prediction Jacobian $J_m(x_t)$ is effectively low-rank, so the endpoint prediction is sensitive to only a small number of directions.
This observation agrees with prior works~\citep{chen2024loco, stanczuk2024intrinsic, pi2026manifold} that high-dimensional data such as images concentrate near lower-dimensional structures.
Isotropic proposals ($A_t(\cdot)=I$), however, assign equal noise variance to every direction.
Consequently, much of the perturbation budget is spent on directions that barely change the endpoint prediction, as also suggested by Fig.~\ref{fig:overview}.

Taken together, these intuitions motivate improving the effectiveness of stochasticity. 
\emph{Can we choose $A_t$ to induce more effective endpoint variation under the same stochasticity scale while preserving the marginal?} 
To address this question, we consider the posterior covariance as a choice for $A_t(\cdot)$ in the next section.
\vspace{-1pt}

%% file: method.tex
\vspace{-2pt}
\section{Covariance-shaped Anisotropic Stochastic Transitions}
\vspace{-4pt}

To address the limitations of isotropic perturbations, we consider \emph{anisotropic} noise-shaping matrices $A_t(x_t)$.
However, an arbitrary choice can make the drift correction required for marginal-preserving SDE sampling (Eq.~\ref{eq:general_sde}) expensive or intractable to evaluate. 
We choose the posterior covariance $\Sigma_{1|t}(x_t)$ for both its directional and computational properties. 
By Eq.~\ref{eq:cov_jac}, it is proportional to the endpoint-prediction Jacobian, allocating more noise to directions that more strongly affect the predicted endpoint. 
Its drift correction simplifies to flow acceleration involving only first-order derivatives of the velocity field, as shown in Sec.~\ref{sec:sampling}.

\vspace{-4pt}
\subsection{Effect of covariance shaping on endpoint variance}
\vspace{-3pt}

We compare isotropic and covariance-shaped proposals at the same state $x_t$ using the endpoint variance approximation in Eq.~\ref{eq:approx_enpdoint_var}. 
To isolate the effect of directional noise allocation, we match their total perturbation norms through trace normalization.



\begin{proposition}[Comparison of noise allocations]
\label{prop:prop}
Fix $t\in(0,1)$ and a state $x_t$ with
$\operatorname{tr}\Sigma_{1|t}(x_t)>0$.
For this comparison, use a common scalar $g_t\ge0$, a step size
$h$, and noise-shaping matrices
\[
\bar A_t^{\mathrm{cov}}(x_t)
=\frac{d\Sigma_{1|t}(x_t)}{\operatorname{tr}\Sigma_{1|t}(x_t)},
\qquad A_t^{\mathrm{iso}}(x_t)=I,
\]
where $d$ is the state dimension.
Both stochastic perturbations have expected squared norm $hg_t^2d$.
Under Eq.~\ref{eq:cov_jac} and the assumptions of Theorem~\ref{thrm:endpoint_variance}, the approximations defined
in Eq.~\ref{eq:approx_enpdoint_var} satisfy
\[
\widetilde{\mathcal V}_h^{\mathrm{cov}}(x_t)
\ge \widetilde {\mathcal V}_h^{\mathrm{iso}}(x_t).
\]
The proof is provided in App.~\ref{app:subsec:variance_ineq}.
\end{proposition}

\begin{wrapfigure}{r}{0.29\textwidth}
    \centering

    \footnotesize
    \vspace{-14pt}
    \captionof{table}{Endpoint variance under matched perturbation norms. (details in App.~\ref{app:detail_spectra})
    }
    \vspace{-5pt}
    \label{tab:endpoint_var_measure}
    \setlength{\tabcolsep}{3.5pt}
    \begin{tabular}{@{}lc@{}}
        \toprule
        Method &$\widetilde V_h$  \\
        \midrule
        Isotropic         & 1.32\\
        Covariance-shaped.    & 124.76 \\
        \midrule
        Ratio 
            & $\times 94.4$ \\
        \bottomrule
    \end{tabular}
    \vspace{-6pt}
\end{wrapfigure}


Proposition~\ref{prop:prop} highlights the importance of how noise is distributed across directions. 
The advantage of covariance shaping stems from Eq.~\ref{eq:cov_jac}: because $\Sigma_{1|t}$ is proportional to the endpoint prediction Jacobian $J_m$, it allocates more noise to directions that strongly affect the endpoint prediction.
The size of this advantage depends on how unevenly this sensitivity is spread across directions.
Fig.~\ref{fig:erank} shows that it is concentrated in a small subset of directions, so isotropic noise spends most of its budget on directions with little effect on the endpoint.
Covariance shaping exploits this structure, yielding a substantial empirical gain of approximately $94\times$ in endpoint variance over isotropic proposals at the same noise scale as reported in Tab.~\ref{tab:endpoint_var_measure} which is based on measurements using eight random prompts from GenEval~\citep{ghosh2023geneval}.





\vspace{-3pt}
\subsection{Sampling from the Covariance-shaped SDE}
\label{sec:sampling}
\vspace{-3pt}

Proposition~\ref{prop:prop} shows that 
the direction in which noise is allocated matters.
Motivated by this, we shape the noise in stochastic transitions with the posterior covariance by setting $A_t := \Sigma_{1|t}$.

\vspace{-6pt}
\paragraph{Covariance-shaped Marginal-preserving SDE.}
Substituting this choice into Eq.~\ref{eq:general_sde} gives
\begin{equation}
dx_t
=
\left[
u_t(x_t)
+
\frac{g_t^2}{2}
\left(
\nabla \cdot \Sigma_{1|t}(x_t)
+
\Sigma_{1|t}(x_t)\nabla \log p_t(x_t)
\right)
\right]dt
+
g_t\Sigma_{1|t}(x_t)^{1/2}dW_t.
\label{eq:cov_subsistute}
\end{equation}

Directly evaluating the drift correction in Eq.~\ref{eq:cov_subsistute} is prohibitively expensive, since the covariance divergence $\nabla \cdot \Sigma_{1|t}(x_t)$ involves second-order derivatives of the velocity field.
Our choice of $A_t = \Sigma_{1|t}$ avoids this cost, using the continuity equation, the entire correction reduces to a flow acceleration that involves only first-order derivatives.
\begin{theorem}[Covariance-aware marginal-preserving SDE]
\label{thrm:cov_sde}
For linear flow matching with
$
A_t(x_t)=\Sigma_{1|t}(x_t),
$
Eq.~\ref{eq:cov_subsistute} simplifies to
\begin{equation}
dx_t
=
\left[
u_t(x_t)
- \frac{g_t^2}{2}(1-t)^2 a_t(x_t)
\right]dt
+ g_t \Sigma_{1|t}(x_t)^{1/2}dW_t,
\label{eq:cov_sde_main}
\end{equation}
where
$$
a_t(x_t) := D_tu_t(x_t)=\partial_t u_t(x_t)+ J_{x_t}u_t(x_t)u_t(x_t).$$
We provide the full proof in App.~\ref{app:subsec:acceleration_proof}.
\end{theorem}

The drift simplification in Theorem~\ref{thrm:cov_sde} makes the marginal-preserving correction tractable through the acceleration $a_t$, without explicitly evaluating the covariance divergence or the product of the covariance with the score.



We sample from our proposed kernel introduced in Eq.~\ref{eq:cov_sde_main}. using Euler--Maruyama discretization:
\begin{equation}
        x_{t+h}
        =
        x_t
        +
        h\left[
            u_t(x_t)
            -
            \frac{g_t^2}{2}(1-t)^2 a_t(x_t)
        \right]+
        g_t\sqrt{h}\,
        \Sigma_{1|t}(x_t)^{1/2}\epsilon,
        \qquad
        \epsilon\sim\mathcal N(0,I).
    \label{eq:ours_sampling}
\end{equation}

\vspace{-12pt}

\paragraph{Covariance-shaped noise sampling.}
Sampling covariance-shaped noise requires computing $\Sigma_{1|t}(x_t)^{1/2}\epsilon$, but explicitly forming the covariance matrix and its square root is prohibitively expensive in high dimensions.
We therefore adopt the Lanczos sampler~\citep{akhtar2026lanczos}, which offers a computationally tractable approximation of this quantity using only covariance--vector products, without explicitly forming either matrix.
Under the Jacobian symmetry approximation, Eq.~\ref{eq:cov_jac} allows each covariance--vector product to be evaluated with a single VJP.
Our default of two Lanczos iterations thus requires two VJPs.
We examine this choice through an ablation in App.~\ref{app:lanczos} and Tab.~\ref{tab:m_ablation}.



\vspace{-6pt}
\paragraph{Computational overhead.}
Each covariance-shaped transition costs four NFE-equivalents, compared with one for an isotropic transition, where one NFE is the cost of a single evaluation of $u_\theta(x,t)$. 
Under our convention, the velocity forward pass and additional derivative pass required for a JVP or VJP are each counted as one NFE. 
We evaluate the forward velocity once while retaining the computational graph and caching the intermediate values needed for differentiation. 
The JVP for computing acceleration $a_t$ reuses these cached values without repeating the forward velocity evaluation. 
Each of the two Lanczos iterations similarly computes a VJP using the retained computational graph, requiring one additional derivative pass each and no additional velocity forward evaluation. 
Overall, our accounting includes one velocity forward pass and three derivative passes.
App.~\ref{app:overhead} provides measured further implementation details.

In practice, our covariance-shaped transitions replace isotropic ones only at branching steps. 
All reported NFE budgets sum these costs over every evaluated particle and step, irrespective of batching. 
Since this accounting is a proxy for model computation, 
Tab.~\ref{tab:runtime_cost} provides measured wall-clock time, showing a 6.1\% overhead in text-to-image generation setup, which we consider small.

\vspace{-5pt}

\vspace{-2pt}
\paragraph{Noise schedules.} 

We use $g_t^{\mathrm{iso}} = c(1-t)^2$ for isotropic transitions, following \citet{kim2025rbf}, and $g_t^{\mathrm{cov}} = ct$ for our covariance-shaped transitions, with $c = 3$ by default.
We choose this schedule to account for the time-dependent scaling introduced by $\Sigma_{1|t}$ in Eq.~\ref{eq:cov_jac} while keeping the overall perturbation magnitudes broadly comparable to those of isotropic perturbations in practice. 
This choice helps us better isolate the effect of directional noise allocation.
Sec.~\ref{sec:ablation} further analyzes these schedules and the sensitivity of performance to $c$.

%% file: related_work.tex
\vspace{-4pt}
\section{Related Work}
\vspace{-5pt}

\subsection{Inference-time reward alignment}
\vspace{-6pt}
Inference-time reward alignment steers pretrained diffusion and flow models toward desired objectives without updating model parameters.
Gradient-based methods, such as DPS~\citep{chung2023dps}, guide denoising using reward gradient.  
SMC-based methods~\citep{singhal2025fksteer, kim2025das, wu2023tds} instead maintain multiple particles, using reward-informed weighting and resampling to favor promising trajectories.
For particle initialization, $\psi$-Sampler~\citep{yoon2025psisampler} generates reward-aware particles, while PATHS~\citep{oh2026paths} uses parallel tempering to explore different reward modes.


Our work studies the stochastic transitions applied at branching steps in SMC-based search algorithms for reward alignment.
This transition design complements advances in algorithm design and particle selection and can be incorporated into more advanced SMC methods, including those that use reward-gradient guidance.

\vspace{-6pt}
\subsection{Covariance in Diffusion and Flow Models}
\vspace{-6pt}
A growing body of work incorporates covariance information at both training and inference time to improve the generation quality of diffusion and flow models. 
At training time, existing approaches learn reverse-process variances~\citep{nichol2021iddpm} or introduce covariance matching objectives~\citep{ou2025optimalcov}.
At inference time, covariance information can also be extracted from pretrained models without additional training.
This enables covariance-aware sampling that improves image generation in the few-step regime~\citep{schioppa2026covarianceSampling}, uncertainty quantification~\citep{manor2024posterioruq}, and improved posterior modeling for inverse problems~\citep{rissanen2025freehunch}.
These advances highlight the value of covariance information for flow-based generative models during both training and inference.

Our work instead focuses on its role in reward alignment for inference-time scaling, where stochastic perturbations should produce distinct endpoint predictions from a shared intermediate state.
This perspective motivates comparing noise allocations and considering the computational cost of sampling from the corresponding marginal-preserving stochastic transition kernels.
Our formulation makes posterior-covariance shaping tractable adopting Lanczos sampler~\citep{akhtar2026lanczos}.

%% file: experiment.tex
\vspace{-5pt}
\section{Experiments}
\vspace{-4pt}

\begin{figure}[t]
    \centering
    \includegraphics[width=0.87\linewidth]{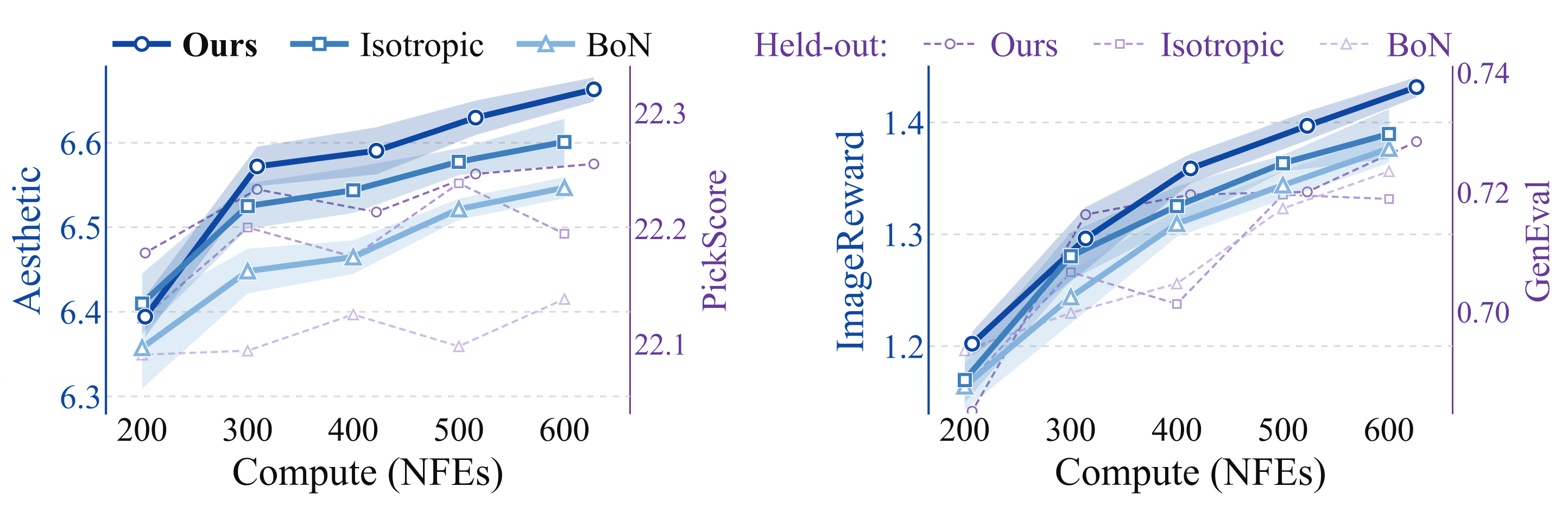}
    \vspace{-6pt}
    \caption{\textbf{Reward alignment performance on text-to-image generation.}
Dashed curves show evaluation metrics that are not optimized during search (right axes).
Shaded bands indicate standard deviation around the mean across five random seeds.
Compute is measured in NFEs and includes the cost of derivative evaluation and noise sampling.
}
    \label{fig:image_results}

    \vspace{4pt}

    \includegraphics[width=0.87\linewidth]{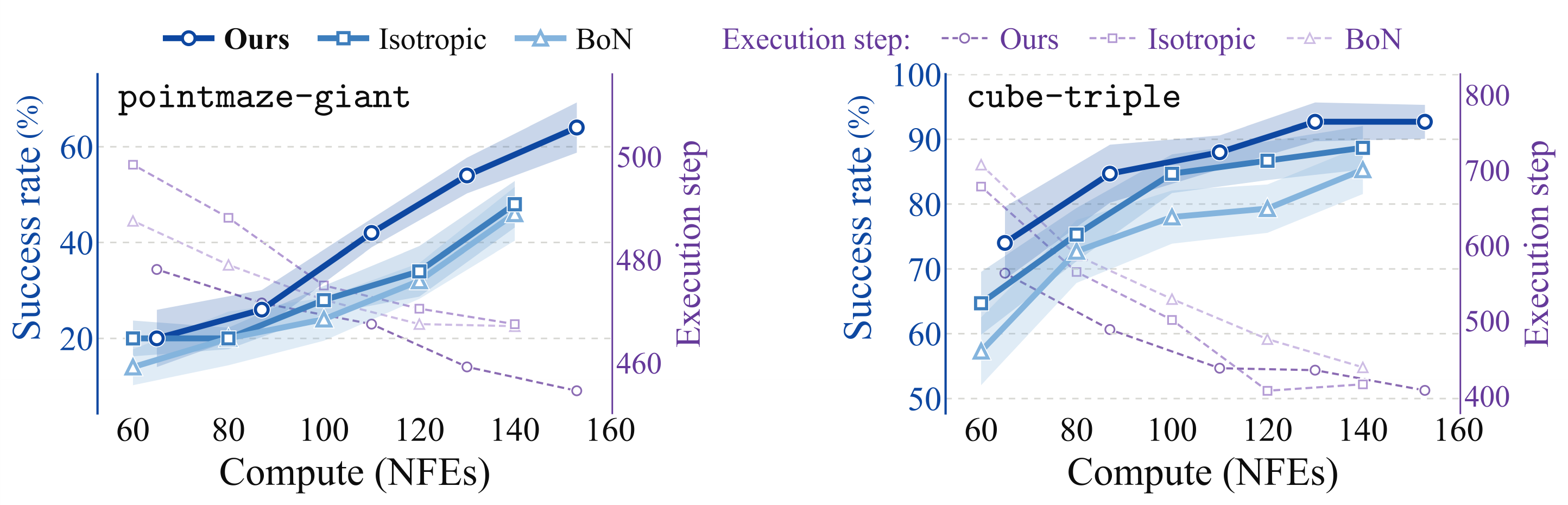}
    \vspace{-6pt}
    \caption{\textbf{Success rate results on Offline-RL tasks}. Performance on \texttt{pointmaze-giant} (left) and \texttt{cube-triple} (right).
Shaded bands indicate standard deviation around the mean across 30 random seeds.
Dashed curves show execution step at inference.}
    \vspace{-8pt}
    \label{fig:rl_results}
\end{figure}

To show the broad effectiveness of our framework, we validate our covariance-shaped stochastic transitions on two distinct domains, reward alignment on text-to-image generation (Sec.~\ref{sec:exp_t2i}) and offline-RL (Sec.~\ref{sec:exp_offlineRL}), covering multiple reward objectives.

We compare against two baselines: Best-of-$N$ (BoN), which generates $N$ samples independently from different initial noise and selects the one with the highest reward, and SMC with isotropic transitions, following FK-Steer~\citep{singhal2025fksteer}.
Our method uses the same SMC procedure and differs only at branching steps, where it replaces the transition with the covariance-shaped transition as described in Sec.~\ref{sec:sampling}.
Detailed setups for baselines and our method are described in App.~\ref{app:reward_align_detail}.

\vspace{-3pt}
\subsection{Reward Alignment on Text-to-Image Generation} \label{sec:exp_t2i}
\vspace{-4pt}
\paragraph{Setup}
We evaluate our method with two distinct rewards.
For aesthetic alignment, we follow the setup of RBF~\citep{kim2025rbf}, using the LAION Aesthetic predictor~\citep{schuhmann2022aesthetic} as the reward model and the same animal prompt set used by \citet{black2024ddpo}, which consists of 45 prompts.
For text--image alignment, we use ImageReward~\citep{xu2023imagereward} as the target reward on GenEval prompt set, which consists of 553 prompts.
All results are averaged over five repeated runs, each using a different random seed.
Following prior works~\citep{singhal2025fksteer, holderrieth2026glassflow}, we also report held-out metrics as a supplementary metric for assessing potential reward hacking.
To this end, we choose PickScore~\citep{kirstain2023pickscore} and GenEval~\citep{ghosh2023geneval}, respectively, that are not optimized during search.

\begin{figure}[!t]
  \centering
  \captionsetup[subfigure]{skip=2.5pt}
    \begin{subfigure}[t]{0.28\textwidth}
        \centering
        \includegraphics[width=\linewidth]{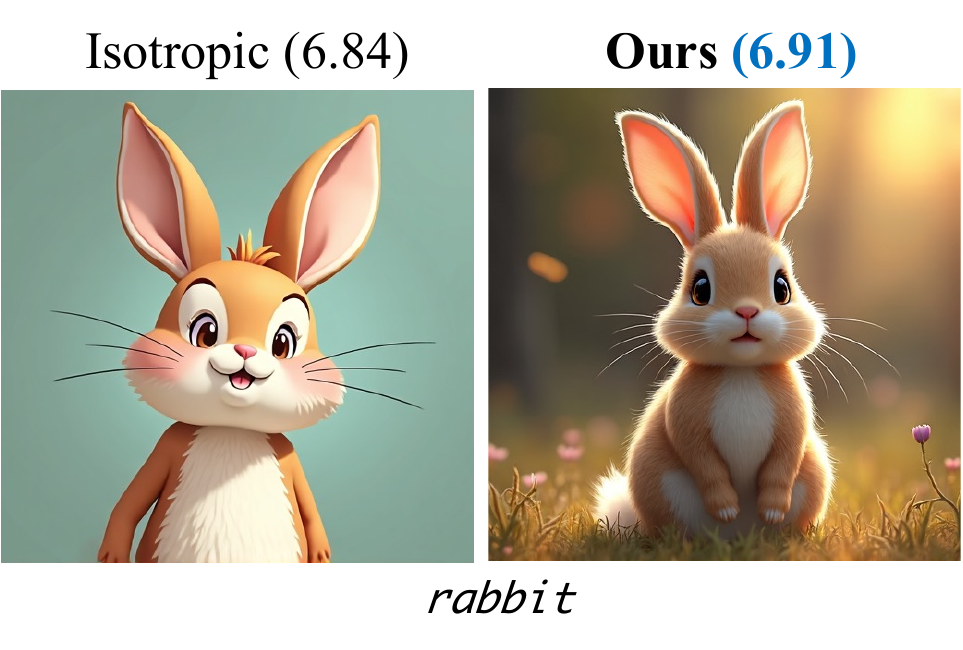}
        \caption{Aesthetic alignment}
        \label{fig:qual_aes}
    \end{subfigure}\hfill
    \begin{subfigure}[t]{0.28\textwidth}
        \centering
        \includegraphics[width=\linewidth]{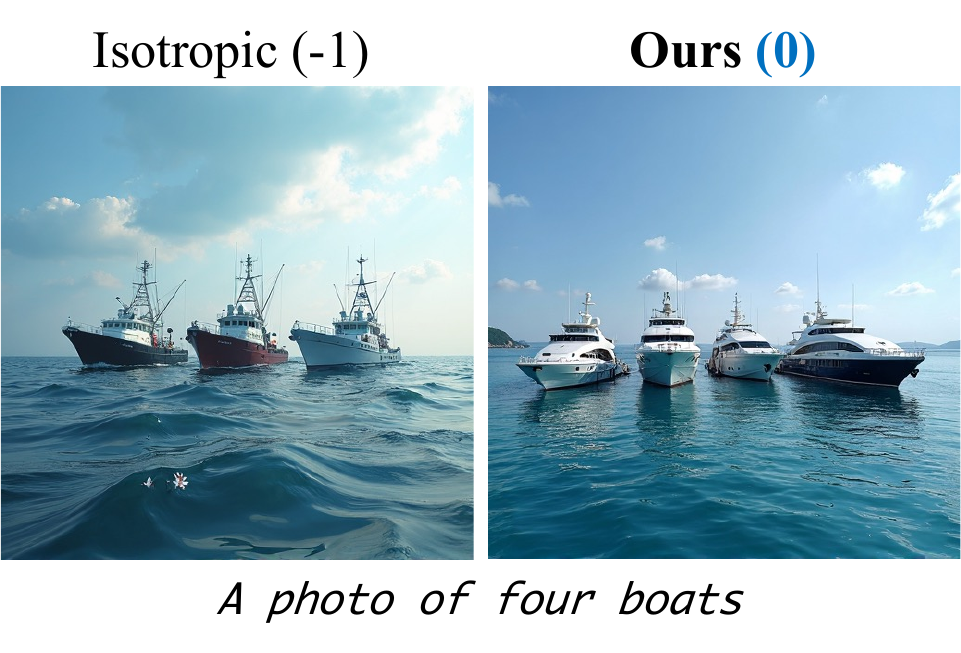}
        \caption{Text--image alignment}
        \label{fig:qual_geneval}
    \end{subfigure}\hfill
    \begin{subfigure}[t]{0.425\textwidth}
        \centering
        \includegraphics[width=\linewidth]{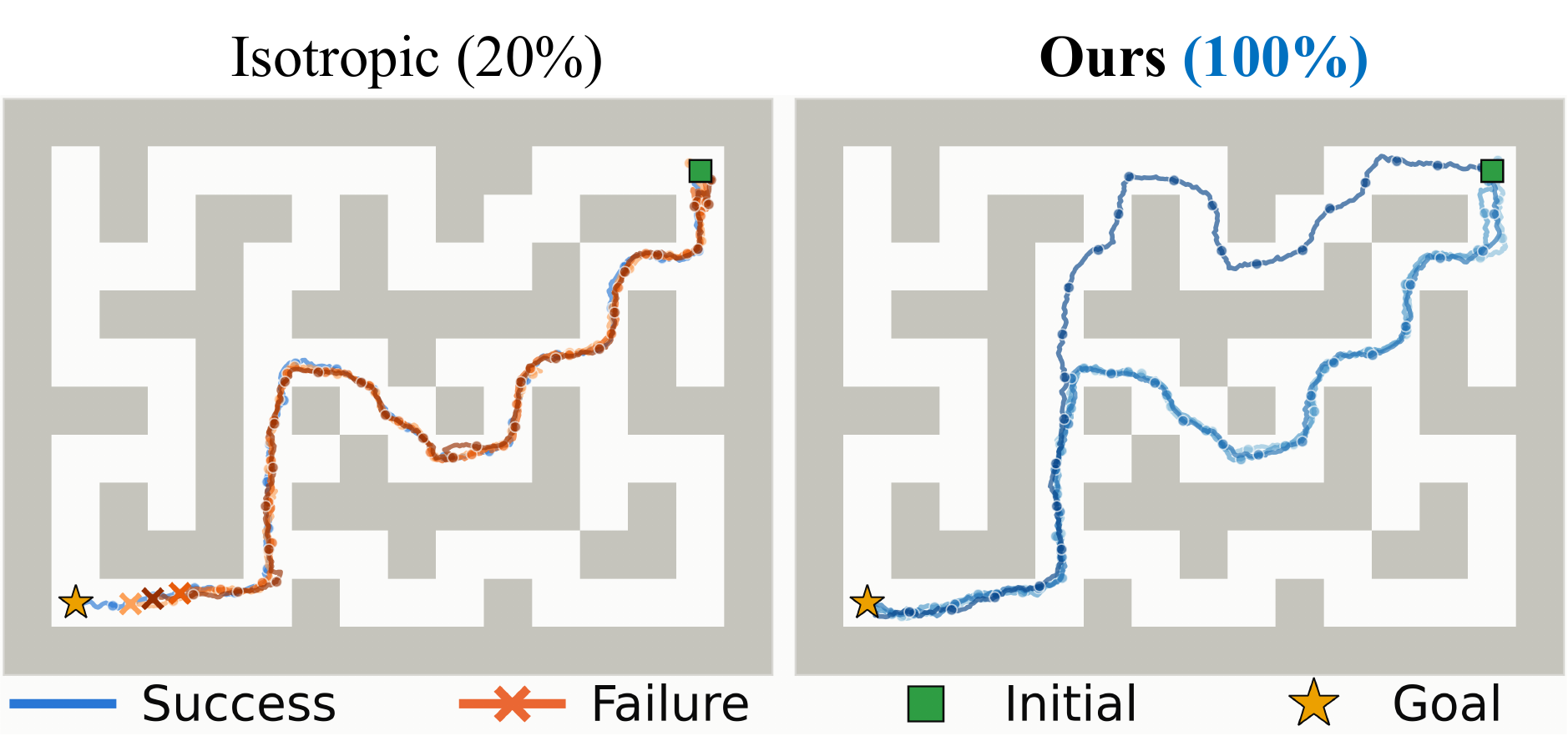}
        \caption{\texttt{pointmaze-giant} navigation}
        \label{fig:maze}
    \end{subfigure}
    \vspace{-1pt}
    \caption{\textbf{Qualitative comparison of isotropic and covariance-shaped transitions.}
Parenthesized values report (a) Aesthetic scores, (b) held-out GenEval-based detection scores, and (c) navigation success rates on \texttt{pointmaze-giant} task. }
    \vspace{-7pt}
    \label{fig:qualitative}
  \label{fig:t2i_result}
\end{figure}

\vspace{-3pt}
\paragraph{Result} 
Fig.~\ref{fig:image_results} presents results across different inference budgets, measured in NFEs. 
As it shows, Covariance-shaped anisotropic proposals improve reward--NFE trade-offs accounting for their additional computational cost. 
For aesthetic alignment, the held-out PickScore remains stable as the aesthetic reward increases, suggesting that the gains do not come from exploiting the reward at the expense of image quality.
For text–image alignment, the held-out GenEval score tends to increase alongside ImageReward as inference-time computation scales, suggesting that higher optimization rewards are accompanied by improved text–image alignment.
The qualitative results in Figs.~\ref{fig:qual_aes}--\ref{fig:qual_geneval} suggest that our propsoed transition kernel can improve both aesthetic quality, including style and texture, and semantic alignment, such as number of objects. More qualitative results are provided in App.~\ref{app:more_qual}.

\vspace{-3pt}
\subsection{Offline-RL} \label{sec:exp_offlineRL}
\vspace{-4pt}

\paragraph{Setup}
For offline-RL, we evaluate our method on OGBench~\citep{park2025ogbench} with QGF~\citep{zhou2026qgf} as the flow backbone, covering both navigation and object manipulation.
In \texttt{pointmaze-giant}, an agent should navigate a large maze to reach a specified goal location.
In \texttt{cube-triple}, a robotic arm should arrange three cubes into a target configuration through pick-and-place manipulation.
For each environment, we report the mean success rate over five tasks, each evaluated with 30 seeds.
We also report execution steps, defined as the number of actions
the agent takes to reach the goal. 
More implementation details are placed in App.~\ref{app:reward_align_detail}.

\vspace{-3pt}
\paragraph{Result} As shown in Fig.~\ref{fig:rl_results}, our method extends the empirical Pareto frontier in both environments, and in \texttt{pointmaze-giant} the gap widens as compute increases.
It also completes the tasks in fewer environment steps, suggesting that the selected actions lead to more direct paths to the goal.
These results suggest that the shape of the perturbations matters substantially, as we analyze further in Sec.~\ref{sec:structure_analysis}:
allocating noise where it matters helps particle-based search make better use of additional inference-time computation.
Together, these results suggest that covariance-shaped transitions improve inference-time search across different domains.

%% file: analysis.tex
\vspace{-4pt}
\section{Analysis}

\vspace{-1pt}
\begin{figure}[!t]
\centering
\captionsetup{skip=3.5pt}
\begin{minipage}[t]{0.65\textwidth}
    \centering
    \includegraphics[width=\linewidth]{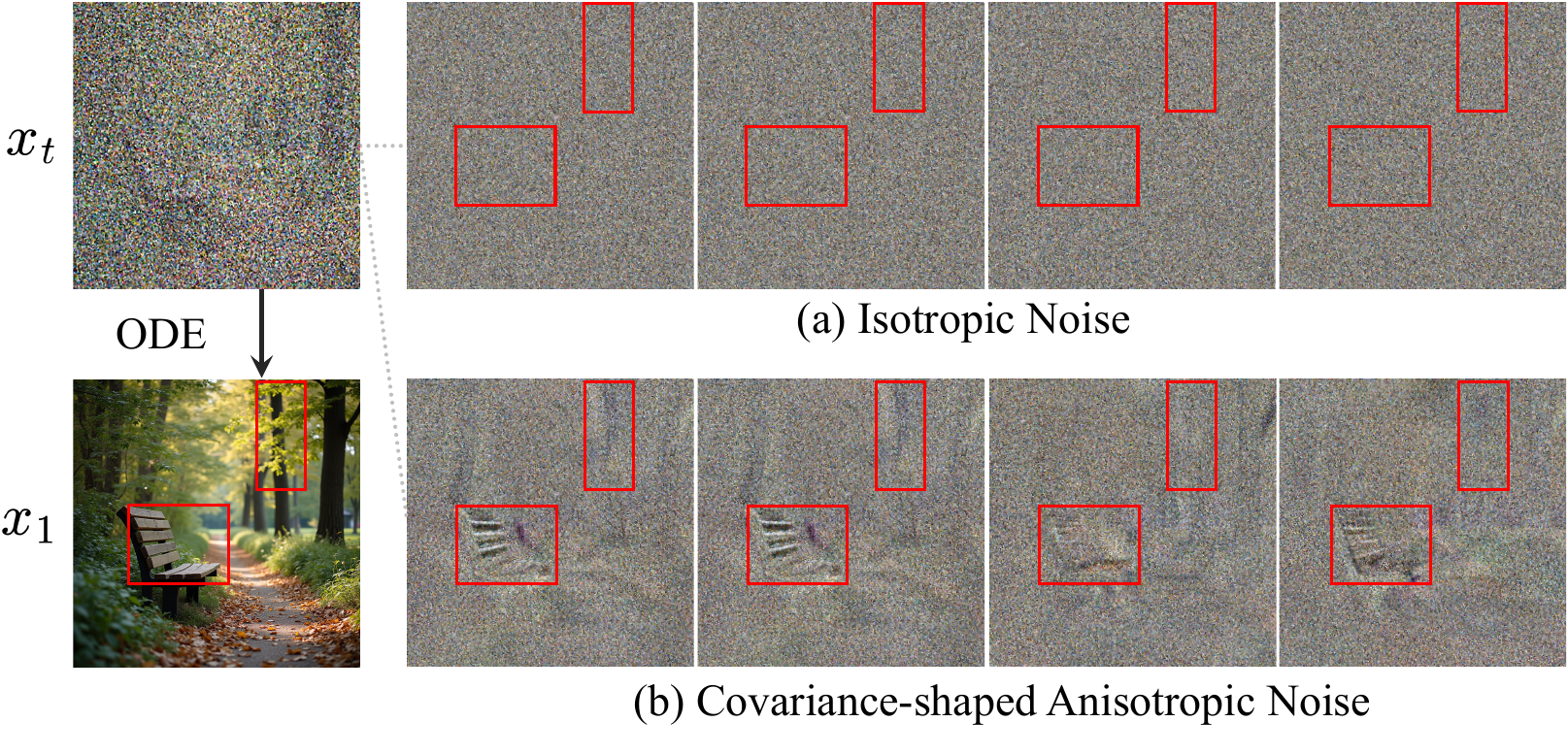}
    \caption{\textbf{Spatial structure of perturbations.}
(a) Isotropic and (b) covariance-shaped perturbations
sampled at the same state $x_t$ where $t{=}0.4$.
Our covariance-shaped perturbations exhibit structure around the bench and background trees, as highlighted by the red boxes.}
    \label{fig:noise_viz_image}
\end{minipage}
\hfill
\begin{minipage}[t]{0.31\textwidth}
    \centering
    \includegraphics[width=0.83\linewidth]{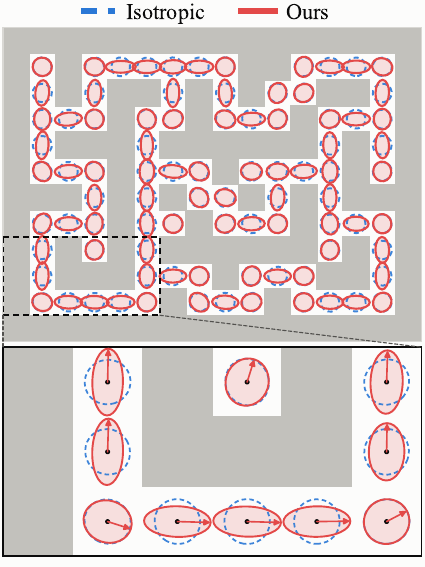}
    \caption{\textbf{Action covariance visualization on maze.} Our framework allocates more noise along navigable directions, avoiding walls.}
    \label{fig:noise_viz_maze}
\end{minipage}
\end{figure}

\subsection{Structure of covariance-aware perturbations.}
\label{sec:structure_analysis}
\vspace{-2pt}


We visualize the perturbations injected by isotropic and covariance-shaped
transitions in image generation and \texttt{pointmaze-giant} to analyze
how noise allocation across regions and directions can affect exploration at inference-time.

Fig.~\ref{fig:noise_viz_image} compares the perturbations injected by
isotropic and covariance-shaped transitions at the same intermediate
state $x_t$. 
Isotropic noise assigns equal variance to every dimension,
regardless of $x_t$. 
Our covariance-shaped perturbations, in contrast,
concentrate around the bench, the main object, and parts of the
background trees, suggesting that covariance shaping reflects the
structure of the image. 
Because the posterior covariance captures both
the magnitude and the directions of uncertainty in the endpoint
prediction (Sec.~\ref{sec:pre_posterior}), these structured
perturbations explore diverse candidates rather than spending the noise
on directions that leave the output nearly unchanged. 



In \texttt{pointmaze-giant}, Fig.~\ref{fig:noise_viz_maze} depicts the injected noise at each agent position as an ellipse aligned with its principal direction, showing that the posterior covariance reflects the local navigation geometry.
Because the backbone generates a chunk of future actions, we first aggregate the horizontal and vertical components of the injected noise. 
We then compute the covariance of this displacement at each position, normalizing its overall scale for visibility.
Isotropic noise spreads equally in all directions, whereas our perturbations concentrate along directions that follow nearby walls.
As a result, the noise varies the agent's motion along navigable paths rather than spending it on directions that lead into obstacles.
Together, these results suggest that covariance-shaped proposals introduce variation where it is meaningful, offering a qualitative explanation of our proposed framework.


\vspace{-3pt}
\subsection{Ablations and Extensions} \label{sec:ablation}
\vspace{-2pt}
We show perturbation norms, sensitivity to noise scale, and compatibility with other advanced SMC methods. 
All ablations and extensions in this section use aesthetic reward alignment with four particles with one fixed seed.

\vspace{-3pt}

\paragraph{Perturbation norm comparison.}

\begin{figure}[!t]
    \centering
    \captionsetup{font=footnotesize, skip=3pt}

    \begin{minipage}[t]{0.34\columnwidth}
        \vspace{0pt}
        \centering
        \includegraphics[width=0.99\linewidth]{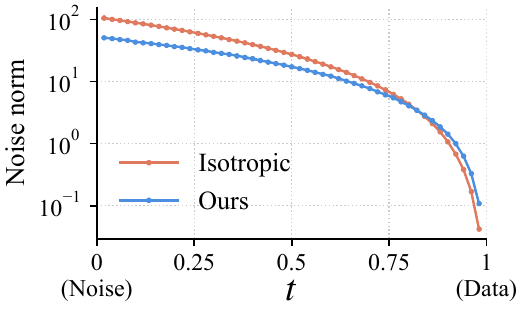}
        \captionof{figure}{
            Perturbation norm comparison under the schedules
            in Sec.~\ref{sec:sampling}.
        }
        \label{fig:norm}
    \end{minipage}\hfill
    \begin{minipage}[t]{0.36\columnwidth}
        \vspace{0pt}
        \centering
        \captionof{table}{
            Aesthetic scores across perturbation scale with varying $c$.
            Matched iso. adjusts $g_t$ during denoising
            to match our perturbation norm.
        }
        \label{tab:c_ablation}

        \footnotesize
        \setlength{\tabcolsep}{3.5pt}
            \begin{tabular}{@{}lrrr@{}}
                \toprule
                Method & $c{=}1$ & $c{=}3$ & $c{=}5$ \\
                \midrule
                Isotropic
                & 6.533 & 6.566 & 6.507 \\
                Matched iso.
                & 6.504 & 6.572 & 6.513 \\
                Ours
                & \textbf{6.545} & \textbf{6.614}
                & \textbf{6.527} \\
                \bottomrule
            \end{tabular}%
    \end{minipage}\hfill
    \begin{minipage}[t]{0.25\columnwidth}
        \vspace{0pt}
        \centering
        \captionof{table}{
        Aesthetic reward under DAS~\citep{kim2025das}, an SMC method that combines reward-gradient guidance. 
        }
        \label{tab:das_analysis}

        \footnotesize
        \setlength{\tabcolsep}{3.5pt}
            \begin{tabular}{@{}lc@{}}
                \toprule
                Method & Aesthetic ($\uparrow$) \\
                \midrule
                Isotropic & 8.607 \\
                Ours & \textbf{9.082} \\
                \bottomrule
            \end{tabular}%
    \end{minipage}
      \par\vspace{-6pt}
\end{figure}

We use separate noise schedules for the two transitions, setting
$g_t^{\mathrm{iso}} = c(1-t)^2$ for the isotropic baseline,
following \citet{kim2025rbf}, and $g_t^{\mathrm{cov}} = ct$
for our method, with $c=3$ by default.
These schedules yield broadly comparable perturbation norms,
accounting for both $g_t$ and the noise-shaping matrix,
as shown in Fig.~\ref{fig:norm}.
While the norms are not identical at every timestep,
covariance-shaped transitions are applied only at branching steps
(Sec.~\ref{sec:sampling}), with all remaining steps using
the same isotropic transition as the baseline.

To strictly distinguish the effect of noise allocation from that of noise magnitude, we vary the noise scale coefficient $c$ and compare our method with two isotropic baselines: the standard baseline described above and a norm-matched variant. 
The norm-matched baseline rescales the isotropic noise at each state $x_t$ using $g_t^{\mathrm{iso,match}}(x_t) = g_t^{\mathrm{cov}}\sqrt{\operatorname{tr}(\Sigma_{1|t}(x_t))/d}$, where $d$ is the state dimension, while adjusting the drift correction accordingly (Eq.~\ref{eq:general_sde}).
This ensures that its total noise variance matches that of our method at the same state, while distributing the noise uniformly across directions. 
As shown in Tab.~\ref{tab:c_ablation}, gains from our method are consistent even under all strictly matched noise scales. 
Taken together, these results demonstrate that directional noise allocation is the main source of improvement in our method.

\vspace{-3pt}

\paragraph{Compatibility with other SMC variants.}


We further verify whether covariance shaping remains beneficial when combined with advanced SMC method. 
We integrate our transitions into DAS~\citep{kim2025das}, an SMC method with tempered reward-gradient guidance. 
We follow the official DAS implementation, using a guidance scale of $0.01$ and a tempering parameter of $\lambda = 0.008$. 
As shown in Tab.~\ref{tab:das_analysis}, replacing the isotropic transitions with our covariance-shaped transitions increases the aesthetic reward, suggesting that covariance shaping can also benefit gradient-guided SMC.

%% file: conclusion.tex
\vspace{-1pt}
\section{Conclusion} 
\vspace{-2pt}
We studied how the shape of the injected stochasticity affects endpoint diversity in marginal-preserving SDE sampling.
Our analysis shows that isotropic noise spends much of its budget on directions that barely change the endpoint prediction. 
We therefore propose covariance-shaped transitions whose marginal-preserving drift correction reduces to a tractable flow acceleration. 
Applied at the SMC, they improve reward–compute trade-offs on text-to-image and offline-RL, suggesting that stochastic transition design is a complementary component of inference-time scaling.

%% file: appendix.tex
\clearpage
\section{Proofs and Derivations} 

This section provides proofs and derivations of the theorems and propositions. App.~\ref{app:subsec:setup} reviews the setup and relevant conditions. We then prove Theorem~\ref{thrm:endpoint_variance} in App.~\ref{app:subsec:endpoint_variance_proof} by bounding the approximation error in the endpoint variance. Using this result, we compare effective endpoint variances in App.~\ref{app:subsec:variance_ineq} to establish Proposition~\ref{prop:prop}. Finally, App.~\ref{app:subsec:acceleration_proof} proves Theorem~\ref{thrm:cov_sde}.

\subsection{Definitions and assumptions}
\label{app:subsec:setup}
\input{proofs/app_proofs_assumptions}
\subsection{Proof of Endpoint Variance Approximation}
\label{app:subsec:endpoint_variance_proof}
\input{proofs/app_proofs_variance}

\subsection{Derivation of Endpoint Variance Inequality}
\label{app:subsec:variance_ineq}
\input{proofs/app_proofs_variance_ineq}

\subsection{Acceleration Form of The Drift Correction}
\label{app:subsec:acceleration_proof}
\input{proofs/app_proofs_acceleration}

\section{Computational Overhead} \label{app:overhead}
\paragraph{Reusing the velocity computation graph.}
As mentioned in Sec.~\ref{sec:sampling}, we reuse the velocity computation graph across acceleration evaluation
and covariance-shaped noise sampling to avoid repeated forward
evaluations during Lanczos iterations.
At a fixed state $(x_t,t)$, the flow acceleration is
\[
    a_t(x_t)
    =
    \partial_t u_t(x_t)
    +
    J_xu_t(x_t)u_t(x_t).
\]
This expression can be evaluated as a Jacobian--vector product of
$(x,t)\mapsto u_t(x)$ along the direction $(u_t(x_t),1)$,
with the direction treated as fixed during differentiation.
We retain the reverse-mode graph of the velocity output for the
subsequent noise-sampling step.

Each Lanczos iteration requires a covariance--vector product.
By Eq.~\ref{eq:cov_jac}, for a vector $v$,
\begin{equation}
    \Sigma_{1|t}(x_t)v
    =
    \frac{(1-t)^2}{t}
    \left[
        v+(1-t)J_xu_t(x_t)v
    \right].
\end{equation}
For the exact flow velocity, the covariance identity implies that
$J_xu_t(x_t)$ is symmetric.
We therefore evaluate these products using vector--Jacobian products,
\begin{equation}
    J_xu_t(x_t)^\top v
    =
    \nabla_{x_t}\left\langle u_t(x_t),v\right\rangle,
\end{equation}
computed by backpropagating through the retained velocity graph,
with $v$ treated as fixed.
For a learned velocity model, this substitution relies on approximate
Jacobian symmetry; it is not an exact identity for an arbitrary
neural network.

The same graph is reused for all Lanczos vectors at the current state.
Thus, each iteration requires one additional backward pass but no
additional velocity forward pass.
For $m$ Lanczos iterations, the incremental sampling cost consists of
$m$ backward passes and the small-matrix operations within Lanczos.
Graph reuse reduces repeated computation at the cost of retaining
intermediate activations.
We release the graph after sampling and construct a new one at the
next state.

\begin{table}[t]
    \centering
    \small
    \setlength{\tabcolsep}{5pt}
    \begin{tabular}{llccc}
        \toprule
        Model
        & Kernel
        & \shortstack{Wall-clock\\ time (s)}
        & \shortstack{Relative\\latency}
        & \shortstack{Peak memory\\(GiB)} \\
        \midrule

        FLUX.1-dev
        & Isotropic
        & 0.39
        & -- 
        & 38.6 \\

        (Aesthetic)
        & Covariance-shaped
        & 1.33
        &  $3.41\times$
        & 47.6 \\

        \midrule

        QGF
        & Isotropic
        & 0.57
        & --
        & 1.14 \\
        
        (\texttt{pointmaze-giant})
        & Covariance-shaped
        & 1.17
        & $2.05\times$
        & 1.72 \\

        \bottomrule
    \end{tabular}

    \caption{
        Computational cost comparison per stochastic transition.
        Each transition processes the indicated particle batch,
        including velocity evaluation, drift correction, noise
        sampling, and state updates.
        Memory denotes the maximum peak allocated GPU memory
        across repetitions.
    }
    \label{tab:kernel_cost}
\end{table}

\begin{table}[t]
    \centering
    \small
    \setlength{\tabcolsep}{3.5pt}
    \begin{tabular}{llcccc}
        \toprule
        Task
        & Kernel
        & \shortstack{Resampling\\count}
        & \shortstack{Wall-clock\\time (s)}
        & \shortstack{Performance\\($\uparrow$)} \\
        \midrule

        FLUX.1-dev
        & Isotropic
        & 2.3
        & 41.72
        & 6.544 \\
         
         (Aesthetic)
        & Covariance-shaped
        & 2.4
        & 44.25
        & 6.591 \\

        \midrule




        QGF
        & Isotropic
        & 1.0
        & 13.34
        & 0.200 \\
        
        (\texttt{pointmaze-giant})
        & Covariance-shaped
        & 1.0
        & 14.35
        & 0.267 \\




        \bottomrule
    \end{tabular}

    \caption{
        Runtime and performance under adaptive resampling.
        Runtime is measured in seconds per returned image or action, including search-time reward evaluations
        and selection.
        Performance denotes Aesthetic score,
        and success rate for the corresponding tasks.
    }
    \label{tab:runtime_cost}
\end{table}

\paragraph{Measured computational cost.}
To complement the NFE accounting, we report wall-clock time and peak GPU memory usage. 
Tab.~\ref{tab:kernel_cost} compares the latency and memory usage of individual transitions, while Tab.~\ref{tab:runtime_cost} reports overall runtime and task performance. 
Since covariance-shaped transitions are applied only at resampling steps, their higher per-transition cost results in a modest increase in overall runtime.
All measurements were performed with four particles on an NVIDIA H200 GPU.


\section{Sequential Monte Carlo for Reward Alignment} \label{app:smc}

\paragraph{SMC with max potentials.}
To prioritize high-reward samples, we adopt the max potential
used in the default text-to-image configuration of
FK-Steer~\citep{singhal2025fksteer}.
For each particle $i$, we maintain its current state $x^{(i)}$,
normalized weight $w^{(i)}$, maximum intermediate reward $M^{(i)}$,
and accumulated log potential $S^{(i)}$ along its ancestral trajectory.
These quantities are updated in place as time advances from $0$ to $1$.
Intermediate rewards are evaluated using
$m_{1|t}(x)=x+(1-t)u_\theta(x,t)$.
Resampling jointly copies $(x^{(i)},M^{(i)},S^{(i)})$
from the selected parent and resets only the particle weights.
For readability, the algorithm displays weights in probability
space; the same updates can be evaluated in log space for
numerical stability.

At each step, we compute the effective sample size (ESS) from the
normalized particle weights. If the ESS falls below $N/2$, we
resample particles according to their weights and reset the weights
to $1/N$. The resulting offspring then evolve with independent noise:
our method uses the covariance-shaped kernel at these branching
steps, while the baseline uses the isotropic kernel. Both methods
use the isotropic kernel when no resampling occurs. Each particle
also carries its running maximum reward $M^{(i)}$ and accumulated
log-potential $S^{(i)}$, which are copied along with its state during
resampling. The terminal correction removes the accumulated
intermediate potentials and applies the final reward.

\begin{algorithm}[t]
\caption{SMC reward alignment with ESS-based resampling.}
\label{alg:smc_reward_alignment}
\begin{algorithmic}[1]

\Require Prior $p_0$, reward $r$, endpoint predictor $m_{1|t}$,
alignment strength $\beta$, particle count $N$
\Require Time grid $0=t_0<\cdots<t_T=1$;
isotropic and covariance-shaped kernels
$K^{\mathrm{iso}}_{t,h}$ and $K^{\mathrm{cov}}_{t,h}$

\State Draw $x^{(i)}\sim p_0$ independently for $i=1,\ldots,N$
\State Initialize $w^{(i)}\gets 1/N$,
$M^{(i)}\gets-\infty$, and $S^{(i)}\gets0$ for all $i$

\For{each consecutive pair $(t,t+h)$ in the time grid}
    \State $\mathrm{ESS}\gets
    \left(\sum_{i=1}^{N}(w^{(i)})^2\right)^{-1}$
    \State $K_{t,h}\gets K^{\mathrm{iso}}_{t,h}$

    \If{$\mathrm{ESS} \le N/2$}
        \State Resample $N$ tuples $(x^{(i)},M^{(i)},S^{(i)})$
        with replacement using probabilities $w^{(i)}$
        \State $w^{(i)}\gets1/N$ for all $i$
        \State For our method, set
        $K_{t,h}\gets\textcolor{oursblue}{K^{\mathrm{cov}}_{t,h}}$
        \Comment{Baseline retains $K^{\mathrm{iso}}_{t,h}$}
    \EndIf

    \For{$i=1,\ldots,N$}
        \State Draw $x^{(i)}\sim K_{t,h}(x^{(i)},\cdot)$
        using independent noise

        \If{$t+h<1$}
            \State $M^{(i)}\gets
            \max\{M^{(i)},r(m_{1|t+h}(x^{(i)}))\}$
            \State $\ell\gets\beta M^{(i)}$
        \Else
            \State $\ell\gets\beta r(x^{(i)})-S^{(i)}$
            \Comment{Terminal correction}
        \EndIf

        \State $w^{(i)}\gets w^{(i)}\exp(\ell)$
        \State $S^{(i)}\gets S^{(i)}+\ell$
    \EndFor

    \State Normalize $w^{(i)}\gets
    w^{(i)}/\sum_{j=1}^{N}w^{(j)}$ for all $i$
\EndFor

\State \Return $\{(x^{(i)},w^{(i)})\}_{i=1}^{N}$
and the particle with the highest reward

\end{algorithmic}
\end{algorithm}

\paragraph{Transition kernels.}
The isotropic baseline uses the same isotropic transition for
both kernels.
Our sampler replaces the branching kernel with the
covariance-shaped transition in Sec.~\ref{sec:sampling} and retains the
isotropic kernel otherwise.
Offspring receive independent noise, including those copied
from the same parent.

\section{Lanczos Sampler Details}
\label{app:lanczos}
In this section, we describe in detail the Lanczos sampler used to build covariance-shaped noise for the stochastic transitions in Sec.~\ref{sec:sampling}.
\paragraph{Lanczos noise sampling.}
The stochastic transition in Eq.~\ref{eq:ours_sampling} requires computing
$\Sigma_{1|t}(x_t)^{1/2}\epsilon$, where
$\epsilon \sim \mathcal{N}(0,I)$.
We approximate this quantity using the Lanczos sampler~\citep{akhtar2026lanczos}, which targets the same matrix square-root–vector product and requires only covariance--vector products.
For a fixed state $x_t$ and time $t \in (0,1)$, write
$\Sigma = \Sigma_{1|t}(x_t)$.

Starting from $q_1 = \epsilon/\|\epsilon\|$, Lanczos successively
applies $\Sigma$ and orthogonalizes the resulting vectors to construct
an orthonormal basis $Q_m = [q_1,\ldots,q_m]$ of the Krylov subspace
\[
    \mathcal{K}_m(\Sigma,\epsilon)
    =
    \operatorname{span}
    \{\epsilon,\Sigma\epsilon,\ldots,\Sigma^{m-1}\epsilon\}.
\]
The projected matrix
\[
    T_m = Q_m^\top \Sigma Q_m \in \mathbb{R}^{m \times m}
\]
is symmetric positive semidefinite  in exact arithmetic.
The approximation is
\begin{equation}
    z_m
    =
    \|\epsilon\| Q_m T_m^{1/2} e_1
    \approx
    \Sigma^{1/2}\epsilon,
\end{equation}
where $e_1 \in \mathbb{R}^m$ is the first coordinate vector.
We compute the small matrix square root by eigendecomposition:
if $T_m = U_m \Lambda_m U_m^\top$, then
$T_m^{1/2} = U_m \Lambda_m^{1/2} U_m^\top$.
If the Krylov subspace stops growing before $m$ iterations,
the construction uses the attained dimension.
The resulting stochastic increment is $g_t\sqrt{h}\,z_m$.

Each iteration requires one covariance--vector product.
By Eq.~\ref{eq:cov_jac}, for the exact marginal velocity,
\begin{equation}
    \Sigma_{1|t}(x_t)v
    =
    \frac{(1-t)^2}{t}
    \left[
        v + (1-t)J_{x_t}u_t(x_t)v
    \right].
\end{equation}
In practice, we substitute the learned velocity $u_\theta$ and,
under the Jacobian symmetry approximation described in App.~\ref{app:overhead},
evaluate the Jacobian--vector product using
\[
    J_{x_t}u_\theta(x_t,t)^\top v
    =
    \nabla_{x_t}
    \langle u_\theta(x_t,t),v\rangle,
\]
with $v$ held fixed during differentiation.
Reusing the velocity computation graph therefore requires one
additional VJP per iteration.
We use $m=2$ by default and examine this choice in the ablation below.

\begin{wraptable}{r}{0.33\textwidth}
    \centering
    \caption{Aesthetic reward and runtime for different
    Lanczos iteration counts $m$.}
    \label{tab:m_ablation}

    \footnotesize
    \setlength{\tabcolsep}{2.5pt}
    \renewcommand{\arraystretch}{1.08}

    \begin{tabular*}{\linewidth}{@{\extracolsep{\fill}}lcc@{}}
        \toprule
        $m$ & Aesthetic ($\uparrow$) & Runtime (s) \\
        \midrule
        $1$ & 6.542 & 43.79 \\
        $2$ & 6.614 & 44.25 \\
        $3$ & 6.622 & 46.13 \\
        $4$ & 6.606 & 47.85 \\
        $5$ & 6.613 & 49.05 \\
        \bottomrule
    \end{tabular*}
\end{wraptable}

The ideal Lanczos construction assumes a symmetric positive
semidefinite covariance operator.
With a learned velocity and finitely many iterations, the resulting
noise is an approximation to the target Gaussian perturbation.


\paragraph{Lanczos iteration ablation.}

We vary the number of Lanczos iterations $m \in \{1,2,3,4,5\}$
and measure aesthetic reward and wall-clock time to assess the
efficiency of our default choice, $m=2$.
Reward performance is similar for $m \geq 2$, while runtime increases  monotonically with $m$.
This suggests that two iterations capture enough covariance structure for effective reward-guided search in our setting, with additional iterations offering limited practical benefit.
These results support $m=2$ as an efficient default, although comparable rewards do not establish convergence of the Lanczos approximation itself.


For $m{=}1$ in Tab.~\ref{tab:m_ablation} , the Lanczos approximation reduces to
$z_1=\sqrt{q_1^\top\Sigma_{1|t}(x_t)q_1}\,\epsilon$,
where $q_1=\epsilon/\|\epsilon\|$.
Thus, it only rescales the initial Gaussian draw without changing
its direction.
Additional iterations introduce Krylov directions that allow
richer covariance shaping.
The lower reward observed at $m=1$ is consistent with this limited
flexibility, suggesting that additional directions are useful
for effective exploration in our setting.

\section{Implementation Details} \label{app:detail}

\subsection{Endpoint diversity visualization}
\label{app:detail_final_samples_viz}

\paragraph{Details of Figure~\ref{fig:diversity_discretization}.}
We use FLUX.1-dev with the prompt ``a photo of a bench.''
Images are generated at a resolution of $512\times512$ using
100 sampling steps and a guidance scale of $3.5$.
Starting from a single initial noise sample, we integrate the
deterministic flow ODE using the Euler solver to obtain a fixed
intermediate state $x_t$ at $t=0.05$.
We then branch from this shared state by applying one
Euler--Maruyama step with either isotropic or covariance-shaped
noise, using independent Gaussian draws across branches.
All subsequent steps use the deterministic Euler solver,
so the variation among candidates within each method originates
from this single stochastic transition.

For this qualitative comparison, the stochastic increments are
\[
\delta_h^{\mathrm{iso}}
=
g_t^{\mathrm{iso}}\sqrt{h}\,\epsilon,
\qquad
\delta_h^{\mathrm{cov}}
=
g_t^{\mathrm{cov}}\sqrt{h}\,
\Sigma_{1|t}(x_t)^{1/2}\epsilon,
\qquad
\epsilon\sim\mathcal{N}(0,I),
\]
where $h$ is the step size.
We set $g_t^{\mathrm{iso}}=5.0$ and choose
$g_t^{\mathrm{cov}}$ heuristically at this fixed state
to obtain a comparable perturbation magnitude.
This scale choice is specific to the state and branching step
used in the visualization and does not enforce exact matching
of the expected squared perturbation norms.

\begin{figure}[!t]
    \centering
    \includegraphics[width=\columnwidth]{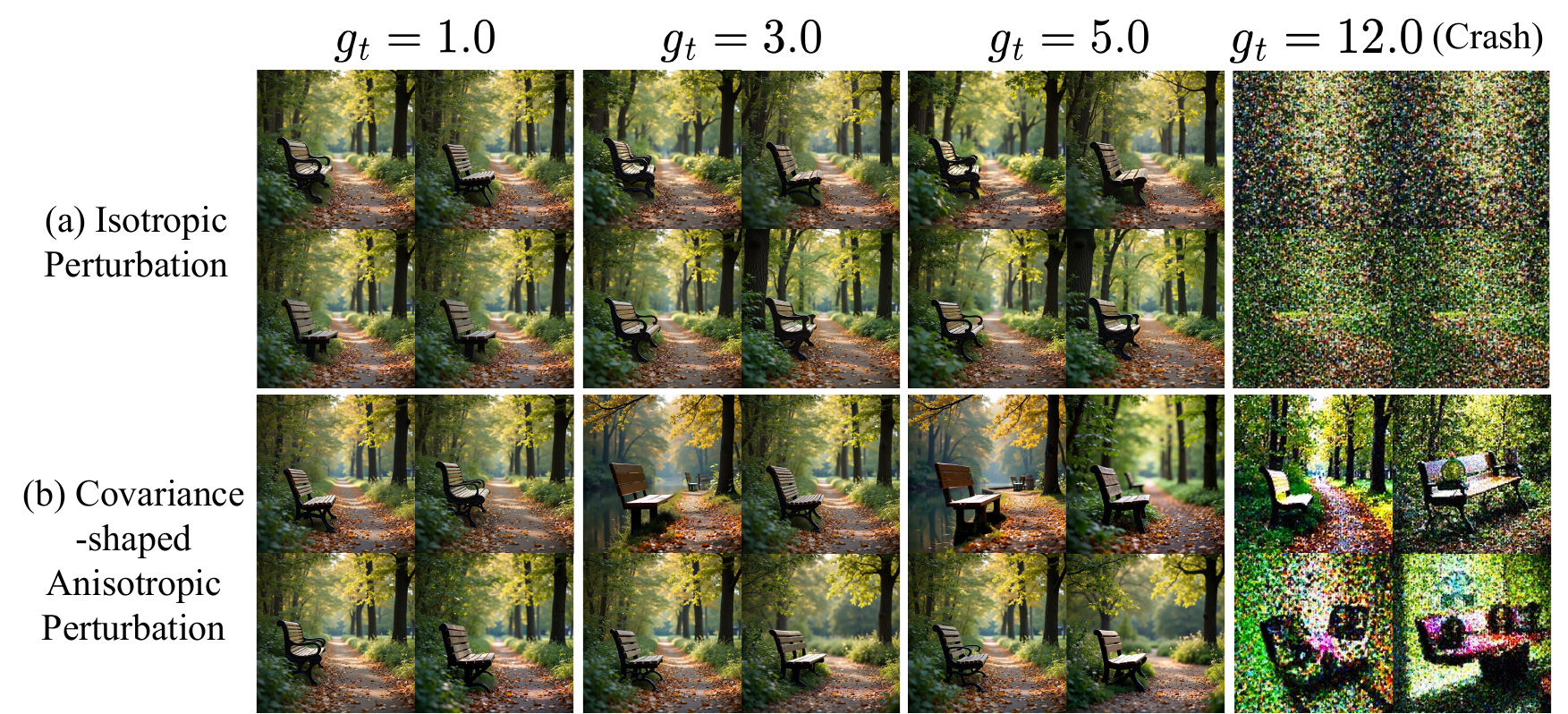}
    \vspace{1pt}
    \caption{
    \textbf{Effect of noise scale on branching diversity.} Samples are generated from a shared intermediate state using one stochastic transition with varying $g_t$, followed by deterministic ODE sampling. Covariance-shaped transitions produce greater visual variation at moderate noise scales, while excessive noise degrades sample quality for both methods.
    }
    \label{fig:diversity_all}
\end{figure}

\paragraph{Scaling the noise schedule.}
Simply increasing $g_t$ can increase endpoint variance, but
may also increase discretization error at a fixed step size.
For isotropic noise, the Euler--Maruyama update is
\[
x_{t+h}
=
x_t+h u_t(x_t)
+
\underbrace{\frac{hg_t^2}{2}\nabla\log p_t(x_t)}
_{\text{drift correction}}
+
\underbrace{g_t\sqrt{h}\,\epsilon}
_{\text{stochastic perturbation}},
\qquad
\epsilon\sim\mathcal N(0,I).
\]
Increasing $g_t$ amplifies not only the random perturbation
but also the drift correction needed to preserve the marginals.
For example, doubling $g_t$ doubles the noise amplitude while
quadrupling the drift correction.
Euler--Maruyama evaluates this correction only at the beginning
of the step, so a larger displacement can make this local
approximation less accurate.
Consequently, the discretized transition can deviate from
the intended marginals even though the continuous-time SDE
preserves them.

Maintaining accuracy as $g_t$ increases therefore generally
requires a smaller step size.
Both the correction and the noise magnitude are controlled
by $hg_t^2$: reducing $h$ proportionally to $g_t^{-2}$
keeps their scales unchanged.
However, this also keeps the leading-order endpoint variance
\[
\widetilde{\mathcal V}_h(x_t)
=
hg_t^2\|J_m(x_t)\|_F^2
\]
unchanged at the same state.
Thus, increasing the noise scale alone faces a trade-off
between endpoint diversity and numerical accuracy.
Covariance shaping aims to improve the endpoint variance
obtained from a given perturbation budget by allocating
noise to more influential directions.

\subsection{Spectral and Endpoint-Variance Measurements}
\label{app:detail_spectra}
We describe the measurements reported in Fig.~\ref{fig:erank}
and Tab.~\ref{tab:endpoint_var_measure}.
We use FLUX.1-dev~\cite{BlackForestLabs2024FLUX1} with the default Euler solver and the eight prompts randomly sampled from GenEval.
To make full Jacobian computation and storage tractable on limited resources, we use an image resolution of $128\times128$, corresponding to a latent dimension of $4096$.


To limit the cost of computing full Jacobians, we evaluate only at
$t \in \{0.2, 0.5, 0.8\}$ along 50-step denoising trajectories.
At each selected timestep, we explicitly compute and store the full
endpoint-prediction Jacobian $J_m(x_t)$ for each of 10 initial noise seeds.
We use these matrices to obtain the eigenvalue spectra and evaluate
the leading-order endpoint variance from
Theorem~\ref{thrm:endpoint_variance},
\[
\widetilde{\mathcal V}_h(x_t)
=
h g_t^2 \operatorname{tr}\!\left(
J_m(x_t) A_t(x_t) J_m(x_t)^\top
\right).
\]

Fig.~\ref{fig:erank} reports spectra averaged over the 10 seeds
at each timestep, while Tab.~\ref{tab:endpoint_var_measure}
reports endpoint-variance estimates averaged over both the seeds
and the three timesteps.

The sampled prompts are:
    \begin{itemize}
        \item ``a photo of a bench''
        \item ``a photo of a purple parking meter and a red laptop''
        \item ``a photo of an orange tv''
        \item ``a photo of two teddy bears''
        \item ``a photo of a backpack below a cake''
        \item ``a photo of a vase''
        \item ``a photo of a person and a bear''
        \item ``a photo of a cat below a backpack''
    \end{itemize}

\subsection{Reward Alignment}
\label{app:reward_align_detail}
\paragraph{SMC Hyperparameters.}
We follow FK-Steer with a normalized ESS threshold of $0.5$.
Particle weights are updated using intermediate rewards evaluated
on posterior-mean endpoint predictions.
We select the final particle with the highest optimization reward
and evaluate all image metrics on that same particle.

To account for differences in reward scale, we use
$\beta = 4.0$ for aesthetic alignment and $\beta = 8.0$
for ImageReward alignment and offline-RL tasks.
To allow resampling when $N=2$, we use a normalized ESS
threshold of $0.75$ for this setting and $0.5$ otherwise.

\paragraph{Text-to-image generation.}
We use FLUX.1-dev as the backbone and generate images at a resolution of $512 \times 512$ using the Euler solver with 100 denoising steps and a guidance scale of 3.5. We use the same random seeds across all methods for a controlled comparison. Fig.~\ref{fig:image_results} reports inference-time scaling results for particle counts $N \in \{2,3,4,5,6\}$.

\paragraph{Offline RL.}
We reproduce QGF as the flow-policy backbone, largely following its official implementation. For each environment, we trained the model for 500k steps using Adam with a constant learning rate of $3 \times 10^{-4}$ and a batch size of 1024. 
Also following the default QGF setting, we use an implicit Q-learning (IQL) critic~\citep{kostrikov2022iql} to estimate the Q-function.

At inference time, we use 20 denoising steps to generate chunks of five future actions. Each action has two dimensions in \texttt{pointmaze-giant} and five in \texttt{cube-triple}, yielding chunk dimensions of 10 and 25, respectively. Fig.~\ref{fig:rl_results} reports inference-time scaling results for particle counts $N \in \{3,4,5,6,7\}$.
The maximum number of execution steps is 500 for
\texttt{pointmaze-giant} and 1,000 for \texttt{cube-triple}.

\section{More Qualitative Results}
\label{app:more_qual}
\begin{figure}[p]
    \centering

    \begin{subfigure}{\textwidth}
        \centering
        \includegraphics[
            width=\linewidth,
            keepaspectratio
        ]{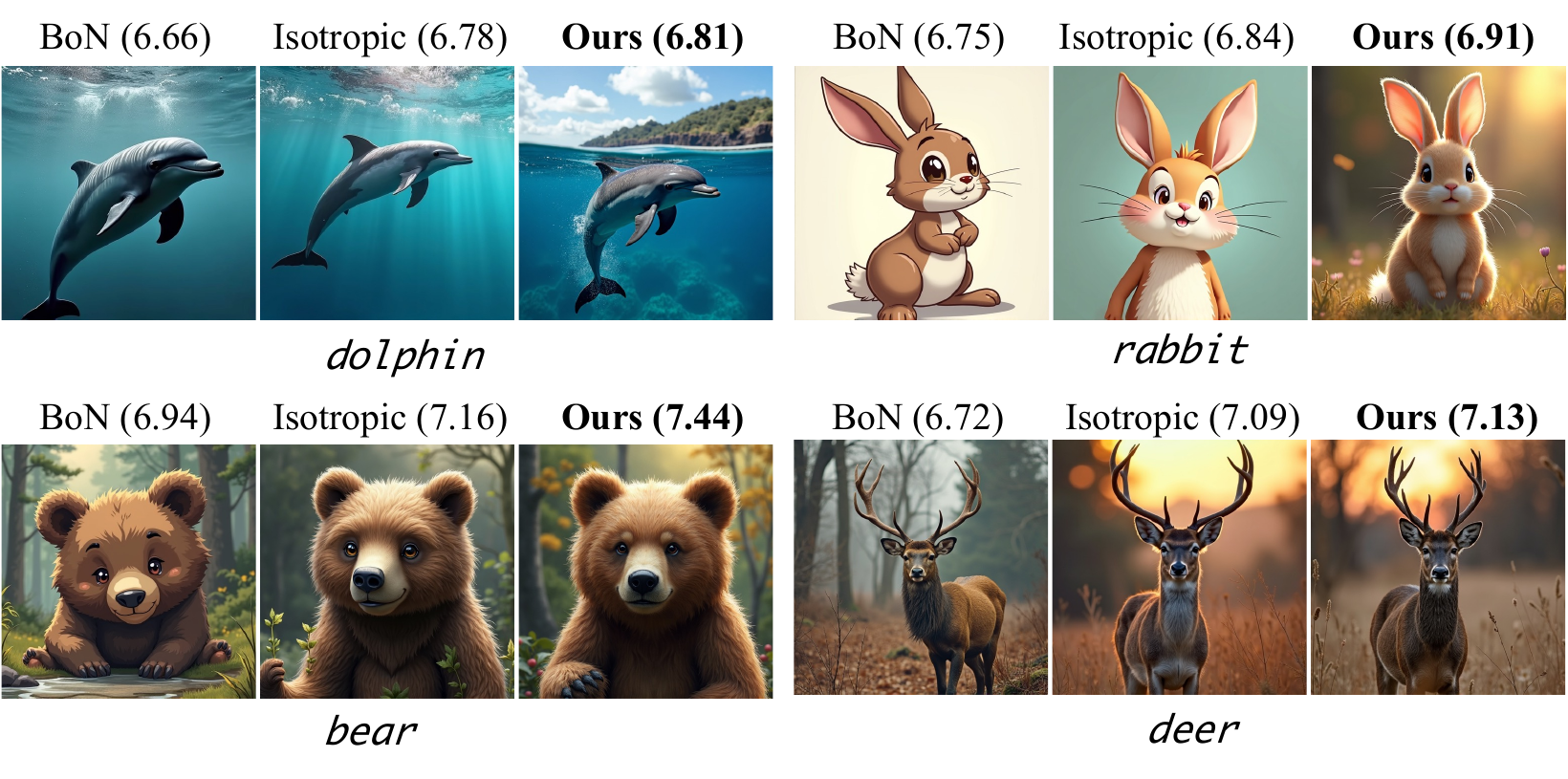}
        \caption{Aesthetic alignment.}
        \label{fig:qualitative_aesthetic}
    \end{subfigure}

    \par\vspace{0.5cm}

    \begin{subfigure}{\textwidth}
        \centering
        \includegraphics[
            width=\linewidth,
            keepaspectratio
        ]{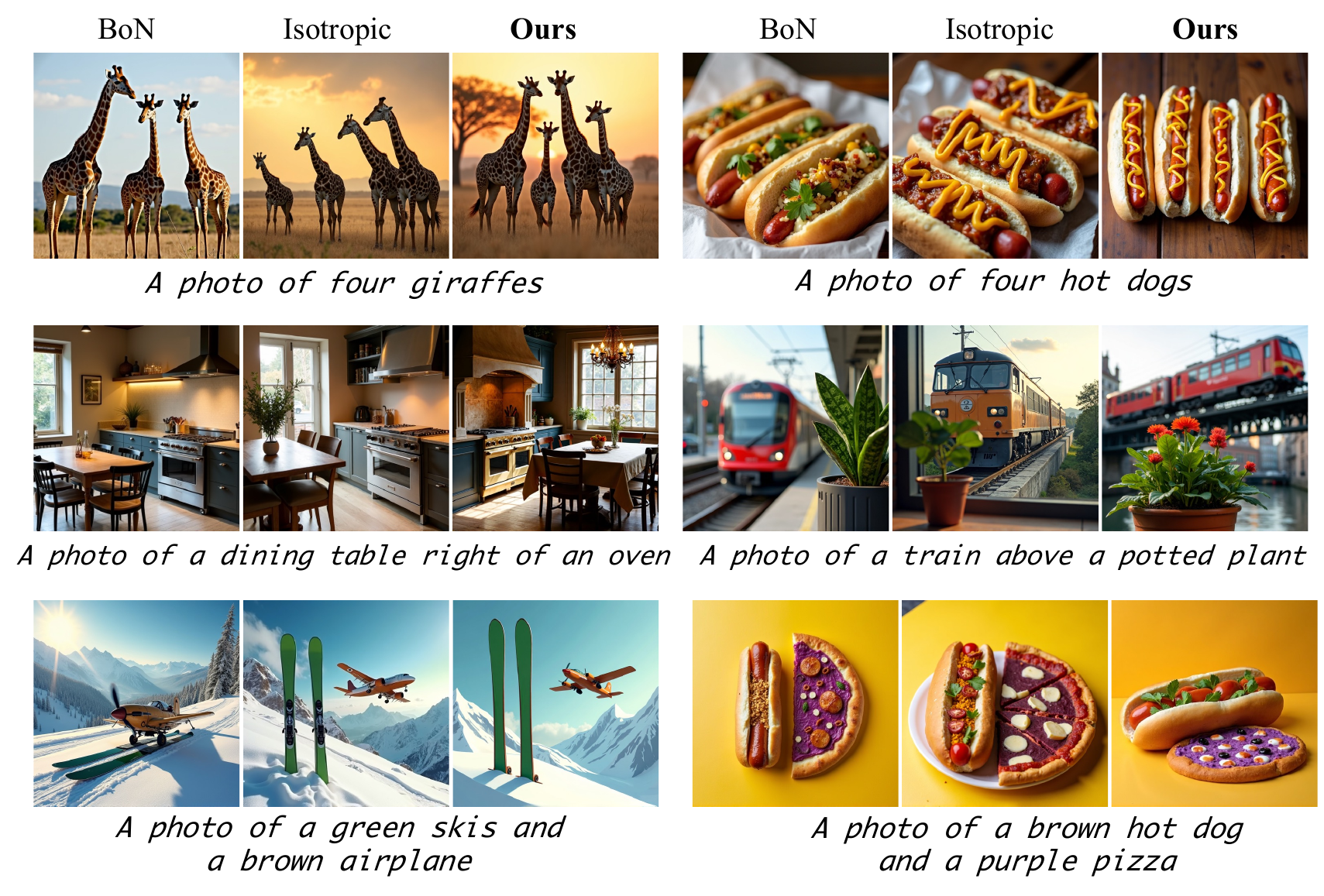}
        \caption{Text--image alignment.}
        \label{fig:qualitative_geneval}
    \end{subfigure}

    \caption{\textbf{Qualitative comparisons} for text-to-image generation.
    Our method produces images that better satisfy the respective objectives.}
    \label{fig:more_qualitative}
\end{figure}

In this section, we present more qualitative results on text-to-image reward alignment.
Fig.~\ref{fig:more_qualitative} shows additional text-to-image samples from BoN, SMC with isotropic transitions, and SMC with our covariance-shaped transitions under the same seeds and compute budget. 
Our method yields higher aesthetic scores in (a) and better adherence to the object counts, spatial relations, and attributes specified in the GenEval prompts in (b).

\section{Approximations}

Our theoretical construction preserves the flow marginals in continuous time when the exact marginal velocity and posterior covariance are used with the prescribed drift correction. 
The practical implementation introduces approximations to make this construction computationally feasible while keeping the additional overhead low.

\paragraph{On the Validity of the Practical Approximations}

    \textbf{Covariance estimation with learned flow.}
    The posterior endpoint covariance satisfies the exact identity as noted in Eq.~\ref{eq:cov_jac}.
    Since the true marginal velocity is unavailable in practice, we estimate the covariance by substituting the pretrained velocity model $u_\theta(x,t)$ into this identity. While the accuracy of this approximation depends on both the learned velocity and its derivatives, prior works~\citep{manor2024posterioruq, schioppa2026covarianceSampling} have shown it to be effective in practice.

\textbf{JVP--VJP substitution.}
We approximate covariance-shaped perturbations using Lanczos iterations, which require covariance--vector products. 
The covariance identity in Eq.~\ref{eq:cov_jac} expresses these products in terms of Jacobian--vector products (JVPs) of the velocity model.
Our default implementation uses vector--Jacobian products (VJPs), following the original setup of the Lanczos sampler~\cite{akhtar2026lanczos}.
For the true marginal velocity, the covariance identity implies that the Jacobian is symmetric. 
This symmetry is not guaranteed for the learned model that have aprroximaiton error, making the substitution an additional approximation.

To assess its practical effect, we compare our default VJP-based Lanczos implementation with a JVP-based variant for aesthetic reward alignment on FLUX.1-dev. Tab.~\ref{tab:jvp_vjp_comparison} reports the mean aesthetic score and runtime.
The JVP-based variant achieves a slightly higher mean aesthetic score at the cost of an approximately $8.8\%$ increase in runtime. 
The relatively close scores support VJPs as a practical option for reducing computational overhead.


    \begin{table}[htbp]
    \centering
    \caption{Comparison of VJP- and JVP-based Lanczos implementations.
    Scores are reported as mean $\pm$ standard deviation.}
    \label{tab:jvp_vjp_comparison}
    \begin{tabular}{lcc}
    \toprule
    Implementation & Aesthetic score & Runtime (s) \\
    \midrule
    VJP & $6.591 \pm 0.028$ & 44.25 \\
    JVP & $6.613 \pm 0.017$ & 48.16 \\
    \bottomrule
    \end{tabular}
    \end{table}

These evaluations provide empirical support for our implementation choices. 
Reducing approximation errors while keeping the additional computational cost low remains a direction for future work.

%% file: proofs/app_proofs_assumptions.tex
\paragraph{Endpoint prediction.}
Consider a flow ODE from prior distribution $x_0\sim p_0=\mathcal N(0, I)$ to the target data distribution $x_1 \sim p_1=p_{\text{data}}$
with linear interpolant
\[
x_t=(1-t) x_0 +tx_1,\qquad u_t(x_t)=\mathbb E[x_1-x_0\mid x_t],
\]
which constructs intermediate marginals $x_t\sim p_t$. The endpoint prediction
\begin{equation}
\label{eq:app:endpoint_predictor}
m_{1\mid t}(x_t):= x_t+(1-t)u_t (x_t) ,
\end{equation}
maps intermediate state $x_t$ to endpoint prediction $m_{1\mid t}(x_t)$, which also corresponds to the posterior mean (Eq.~\ref{eq:posterior_mean}).
We assume that $m_{1\mid t}(\cdot)$ is twice continuously
differentiable, its Jacobian is jointly continuous
in $t$ and $x$, and its second derivatives have at most polynomial growth, uniformly over neighboring time.
The posterior covariance is written as
\[
\Sigma _{1\mid t} (x_t) :=\operatorname{Cov}(x_1\mid x_t).
\]
\paragraph{Marginal preserving SDE transitions.}
As introduced in Sec.~\ref{sec:pre_sde}, SDEs that preserve the original marginal distribution of the flow model are formulated as
\[
dx_t = b_t(x_t) dt + g_tA_t(x_t)^{1/2}dW_t,
\]
where $b_t(x_t) = u_t(x_t)+\frac{g_t^2}{2}(\nabla \cdot A_t(x_t) + A_t(x_t)\nabla\log p_t(x_t))$
with a positive semidefinite matrix $A_t(x_t)$.
Deriving an Euler-Maruyama step,
\[
x_{t+h}=\underbrace{x_t +hb_t(x_t)}_{=:\bar{x}_{t+h}} +\underbrace{g_t \sqrt{h} A_t(x_t)^{1/2} \epsilon}_{=:\delta_h},
\qquad \epsilon \sim \mathcal N(0,I).
\]
By defining
\[
\bar x_{t+h} := x_t+hb_t(x_t),
\qquad \delta_h:=g_t\sqrt{h}A_t(x_t)^{1/2}\epsilon,
\]
the single solver step can be written as a sum of the expectation and the  stochastic term as
\begin{equation}
\label{eq:app:param_step}
x_{t+h} = \bar x_{t+h} +\delta _h.
\end{equation}
We define the \textit{endpoint variance} (Definition~\ref{def:endpoint_variance}) as
\begin{equation*}
\mathcal V_h(x_t)
:=
\operatorname{tr}
\operatorname{Cov}\!\left(
m_{1|t+h}(x_{t+h})\mid x_t
\right)
\end{equation*}
to measure how the final endpoint is expected to vary by this transition.

%% file: proofs/app_proofs_variance.tex
This section justifies the approximation of endpoint variance suggested at Theorem~\ref{thrm:endpoint_variance}, under settings and assumptions described in App.~\ref{app:subsec:setup}. Here, $O_p(\cdot)$ and $o_p(\cdot)$ denote the order in probability, and $O_{L^2}(h)$ or $o_{L^2}(h)$ are used to represent a random vector, whose root mean square is $O(h)$ or $o(h)$, respectively. 

\textbf{Theorem 1.}
\textit{Assume that the endpoint predictor $m_{1|t}(\cdot)$ is twice continuously differentiable,}
\[
\begin{aligned}
\mathcal V_h(x_t) &= \widetilde{\mathcal V}_h(x_t)+o(h),\\
\widetilde{\mathcal V}_h(x_t)
&:= h g_t^2\operatorname{tr}\!\left(
J_{m}(x_t) A_t(x_t)
J_{m}(x_t)^\top\right).
\end{aligned}
\]

\begin{proof}
\label{proof:thrm:endpoint_variance}
For fixed $x_t$, conduct first-order Taylor expansion on $m_{1\mid t+h}(x_{t+h})$ around $\bar x_{t+h}$ to get
\begin{equation}
\label{eq:app:taylor}
m_{1\mid t+h}(x_{t+h}) = m_{1\mid t+h}(\bar x_{t+h}) + J_{ x_{t+h}}m_{1\mid t+h}(\bar x_{t+h}) \delta_h + R_h,
\end{equation}
where 
\[
R_h =  \int_0^1 (1-r) D_{x_{t+h}}^2 m_{1\mid t+h}(\bar x_{t+h}+r\delta _h)[\delta_h, \delta_h]dr
\]
Since $m_{1\mid t}(\cdot)$ has second derivative with polynomial bound, there exist a constant $C>0$ and $q>0$ such that
\[
\|D_{x_{t+h}}^2m_{1\mid t+h}({x_{t+h}})\|\le C(1+\|{x_{t+h}}\|^q),\qquad {x_{t+h}}\in\mathbb R^d.
\]
Therefore when $\bar x_{t+h}\rightarrow x_t$, so that $\bar x_{t+h}$ is bounded at small value $h$,
\begin{align*}
\|R_h\|=&\left\|\int_0^1(1-r)D_{x_{t+h}}^2 m_{1\mid t+h}(\bar x_{t+h}+r\delta_h)[\delta_h ,\delta_h]dr\right\|\\
\le&\int_0^1(1-r)\|D_{x_{t+h}}^2 m_{1\mid t+h}(\bar x_{t+h}+r\delta_h)[\delta_h,\delta_h]\|dr\\
\le&\int_0^1(1-r)\| D_{x_{t+h}}^2 m_{1\mid t+h}(\bar x_{t+h}+r\delta_h)\|\|\delta_h\|^2dr\\
\le& C(1+\|\bar x_{t+h}\|^q +\|\delta_h\|^q)\|\delta_h\|^2\\
\le& C(1+\|\delta_h\|^q)\|\delta_h\|^2
\end{align*}
for some constant $C$. Taking expectation on square of both sides leads to
\begin{equation}
    \mathbb E[\|R_h\|^2 ]
\le C \;\mathbb E\!\left[\|\delta_h\|^4+2\|\delta_h\|^{q+4}+\|\delta_h\|^{2q+4}\right]
=O(h^2).
\label{eq:app:rh_ineq}
\end{equation}

Since $\delta_h=\sqrt{h}\,g_tA_t(x_t)^{1/2}\epsilon$ with $\epsilon\sim\mathcal{N}(0,I)$, we have $\mathbb{E}\|\delta_h\|^r=O(h^{r/2})$ for every $r>0$. Hence $\mathbb{E}\|R_h\|^2=O(h^2)$, which implies $R_h=O_{L^2}(h)$.

Substituting result from this inequality (Eq.~\ref{eq:app:rh_ineq}) back to Eq.~\ref{eq:app:taylor} leads to
\[
m_{1\mid t+h}(x_{t+h}) = m_{1\mid t+h}(\bar x_{t+h}) + J_{ x_{t+h}}m_{1\mid t+h}(\bar x_{t+h}) \delta_h + O_{L^2}(h).
\]
Since $\bar x_{t+h}\to x_t$, joint continuity of endpoint prediction implies
\[
J_{x_{t+h}}m_{1|t+h}(\bar x_{t+h})=J_{x}m_{1\mid t}(x _t)+o(1).
\]
Therefore
\[
m_{1\mid t+h}(x_{t+h})=m_{1\mid t+h}(\bar x_{t+h})+J_{x_t}m_{1\mid t}(x_t)\delta_h +o(1) \delta_h + O_{L^2}(h).
\]
Again,
\[
\mathbb E [\|\delta_h\|^2] = O(h),
\qquad{\mathbb E [\|\delta_h\|^2o(1)^2]}=o( h)
\]
leads to
\[
m_{1\mid t+h}(x_{t+h})=m_{1\mid t+h}(\bar x_{t+h})+J_{x_t}m_{1\mid t}(x_t)\delta_h + o_{L^2}(\sqrt h).
\]
Therefore subtracting expectation of both sides yields
\[
m_{1\mid t+h}(x_{t+h})-\mathbb E[m_{1\mid t+h}(x_{t+h})]
=
J_{x_t}m_{1\mid t}(x_t)\delta_h 
+o_{L^2}(\sqrt h).
\]
Taking trace of covariance of endpoint predictor to estimate endpoint variance, gives
\begin{align*}
\mathcal V_h(x_t)
:=&
\operatorname{tr}
\operatorname{Cov}\!\left(
m_{1|t+h}(x_{t+h})\mid x_t
\right)\\
=&
\mathbb E\left[
    \left\|m_{1|t+h}(x_{t+h})-\mathbb E[m_{1|t+h}(x_{t+h})]\right\|^2
    \mid x_t
\right]\\
=&
\mathbb E[\|J_{x_t}m_{1\mid t}(x_t)\delta_h 
+o_{L^2}(\sqrt h)\|^2\mid  x_t]\\
=&\mathbb E[\|J_{x_t}m_{1\mid t}(x_t)\delta_h \|^2\mid  x_t]
+\mathbb E[2[J_{x_t}m_{1\mid t}(x_t)\delta_h ]^\top o_{L^2}(\sqrt h)\mid  x_t]\\
&+\mathbb E[\|o_{L^2}(\sqrt h)\|^2\mid  x_t].\\
\end{align*}
Let \(L_h := J_{x_t} m_{1\mid t}(x_{t})\delta_h\) for simplicity, and
denote  \(r_h=o_{L^2}(\sqrt h)\).
Since \(L_h=O_{L^2}(\sqrt h)\), the Cauchy--Schwarz
inequality gives
\begin{align*}
\left|\mathbb E[2L_h^\top r_h \mid x_t]\right|
&\le
2\sqrt{\mathbb E[\|L_h\|^2 \mid x_t]}
 \sqrt{\mathbb E[\|r_h\|^2 \mid x_t]} \\
&= O(\sqrt h)\,o(\sqrt h) \\
&= o(h).
\end{align*}
Hence, 
\begin{align*}
\mathcal V_{h}(x_t)=&
\mathbb E\left[ \|J_{x_t}m_{1\mid t}(x_t)\delta_h\|^2\mid x_{t}\right]+o(h)\\
=&\operatorname{tr}
\operatorname{Cov}\!\left[ J_{x_t}m_{1\mid t}(x_t)\delta_h\mid x_{t}\right]+o(h)\\
=&hg_t^2 \operatorname{tr}(J_{x_t}m_{1\mid t}(x_t) A_t(x_t)J_{x_t}m_{1\mid t}(x_t)^\top)+o(h).
\end{align*}
Therefore, the approximation is justified, with an error of $o(h)$.
\begin{equation}
\label{eq:app:var_approx}
\mathcal V_h(x_t) = \underbrace{hg_t^2 \operatorname{tr}(J_{x_t}m_{1\mid t}(x_t) A_t(x_t)J_{x_t}m_{1\mid t}(x_t)^\top)}_{=\widetilde{\mathcal V}_h(x_t)}+o(h)\\
\end{equation}
\end{proof}

%% file: proofs/app_proofs_variance_ineq.tex
Based on the endpoint variance approximation shown in App.~\ref{app:subsec:endpoint_variance_proof}, this section shows derivation of inequality between endpoint variance approximations induced by isotropic and covariance-shaped proposal, which is presented at Proposition.~\ref{prop:prop}.

\textbf{Proposition 1} (Comparison of noise allocations)
\textit{Fix $t\in(0,1)$ and a state $x_t$ with
$\operatorname{tr}\Sigma_{1|t}(x_t)>0$.}
\textit{For this comparison, use a common scalar $g_t\ge0$, a step size
$h$, and noise-shaping matrices}
\[
\bar A_t^{\mathrm{cov}}(x_t)
=\frac{d\Sigma_{1|t}(x_t)}{\operatorname{tr}\Sigma_{1|t}(x_t)},
\qquad A_t^{\mathrm{iso}}(x_t)=I,
\]
\textit{where $d$ is the state dimension.
Both stochastic perturbations have expected squared norm $hg_t^2d$.
Under Eq.~\ref{eq:cov_jac} and the assumptions of Theorem~\ref{thrm:endpoint_variance}, the approximations defined
in Eq.~\ref{eq:approx_enpdoint_var} satisfy}
\[
\widetilde{\mathcal V}_h^{\mathrm{cov}}(x_t)
\ge \widetilde {\mathcal V}_h^{\mathrm{iso}}(x_t).
\]

\begin{proof}
Fix $t\in (0,1)$ and $x_t\in \mathbb R^d$. For the isotropic transition and covariance shaped transition, let the noise shaping matrices
\[
A_t^{\mathrm{iso}}(x_t)=I,
\quad
\bar A_t^{\mathrm{cov}}(x_t)=\frac{d\Sigma_{1\mid t}(x_t)}{\operatorname{tr}\Sigma_{1\mid t}(x_t)}
\]
respectively, to match the expected squared norm of perturbation by trace normalization. Assume ${\operatorname{tr}\Sigma_{1\mid t}(x_t)}\ne 0$. Recall that from Eq.~\ref{eq:cov_jac}, Jacobian-covariance equality holds as
\[
J_{x_t}m_{1\mid t}(x_t) = \frac{t}{(1-t)^2}\Sigma_{1\mid t}(x_t)
\]
and from Eq.~\ref{eq:app:var_approx}, the endpoint variance can be approximated with
\[
\widetilde{\mathcal V}_h(x_t) =hg_t^2 \operatorname{tr}(J_{x_t}m_{1\mid t}(x_t) A_t(x_t)J_{x_t}m_{1\mid t}(x_t)^\top).
\]
The isotropic noise shaping matrix yields endpoint variance approximation as
\[
\widetilde{\mathcal V}_h^\mathrm{iso} (x_t)
= hg_t^2\frac{t^2}{(1-t)^4}\operatorname{tr}\left(\Sigma_{1\mid t}^2 (x_t)\right)
=hg_t^2\frac{t^2}{(1-t)^4}\sum _i\lambda_i^2
\]
where $\lambda_i$ is the $i$-th eigenvalue of $\Sigma_{1\mid t}(x_t)$.
Since the covariance matrix $\Sigma_{1|t}$ is ideally symmetric, we substitute $\Sigma_{1\mid t}$ to $\Sigma_{1\mid t }^\top$.
Similarly, the covariance shaped noise leads to the endpoint variance approximation of
\[
\widetilde{\mathcal V}_h^\mathrm{cov} (x_t)
=hg_t^2\frac{t^2}{(1-t)^4}\frac{d\operatorname{tr}\left(\Sigma_{1\mid t}^3(x_t)\right)}{\operatorname{tr}\left(\Sigma_{1\mid t}(x_t)\right)}
=hg_t^2\frac{t^2}{(1-t)^4}\frac{d\sum_i\lambda_i^3}{\sum_i\lambda_i}.
\]
Let the difference between $\widetilde {\mathcal V}_h^\mathrm{cov} (x_t)$ and $\widetilde {\mathcal V}_h^\mathrm{iso}(x_t)$ as
\[
\Delta \widetilde{\mathcal V}_h(x_t):=\widetilde {\mathcal V}_h^\mathrm{cov}(x_t)-\widetilde {\mathcal V}_h^\mathrm{iso}(x_t).
\]
Then
\begin{align*}
\Delta\widetilde{\mathcal V}_h(x_t)
=&hg_t^2\frac{t^2}{(1-t)^4}\left[\frac{d\sum_i\lambda_i^3}{\sum_i\lambda_i}-\sum_i\lambda_i^2\right]\\
=&hg_t^2\frac{t^2}{(1-t)^4}\left[{\sum_i\lambda_i}\right]^{-1}\left[{d\sum_i\lambda_i^3}-\sum_i\lambda_i^2{\sum_i\lambda_i}\right]\\
=&hg_t^2\frac{t^2}{(1-t)^4}\left[{\sum_i\lambda_i}\right]^{-1}\left[{d\sum_i\lambda_i^3}-\sum_i\lambda_i^3-\sum_{i \ne j}\lambda_i^2 \lambda _j\right]\\
=&hg_t^2\frac{t^2}{(1-t)^4}\left[{\sum_i\lambda_i}\right]^{-1}
\left[{(d-1)\sum_i\lambda_i^3}-\sum_{i \ne j}\lambda_i^2 \lambda _j\right]\\
=&hg_t^2\frac{t^2}{(1-t)^4}\left[{\sum_i\lambda_i}\right]^{-1}
\left[\sum_{i<j}(\lambda_i^3+\lambda_j^3-\lambda_i^2\lambda_j-\lambda _j^2\lambda_i)\right]\\
=&hg_t^2\frac{t^2}{(1-t)^4}\left[{\sum_i\lambda_i}\right]^{-1}
\left[\sum_{i<j}(\lambda _i-\lambda_j)^2(\lambda_i+\lambda_j)\right] \ge 0.\\
\end{align*}
It is a nonnegative value since a covariance matrix is positive semidefinite and has nonnegative eigenvalues. Therefore
\[
\Delta \widetilde{\mathcal V}_h(x_t)\ge 0
\quad\Leftrightarrow\quad
\widetilde {\mathcal V}_h^\mathrm{cov}(x_t)
\ge
\widetilde {\mathcal V}_h^\mathrm{iso}(x_t).
\]
\end{proof}

%% file: proofs/app_proofs_acceleration.tex
We now prove Theorem~\ref{thrm:cov_sde} by relating the conditional velocity covariance to the acceleration of the marginal flow.

\textbf{Theorem 2} (Covariance-aware marginal-preserving SDE).
\textit{For linear flow matching with $A_t(x_t)=\Sigma_{1|t}(x_t)$, Eq.~\ref{eq:cov_subsistute} simplifies to}
\[
dx_t
=
\left[
u_t(x_t)
- \frac{g_t^2}{2}(1-t)^2 a_t(x_t)
\right]dt
+ g_t \Sigma_{1|t}(x_t)^{1/2}dW_t,
\]
\textit{where}
\[
a_t(x_t)
:= D_tu_t(x_t)
= \partial_t u_t(x_t)+J_{x_t}u_t(x_t)u_t(x_t).
\]

\begin{proof}
Assume finite second moments and sufficient regularity to justify the differentiation and integration by parts below. We use the convention
\[
(\nabla \cdot M)_i = \sum_j \partial_{x_j}M_{ij}
\]
for a matrix-valued function $M$.

Along each linear interpolant path, the sample-wise velocity is
\[
v:=v_t=\frac{x_1-x_t}{1-t}=x_1-x_0,
\qquad t\in(0,1).
\]
Thus,
\[
\frac{dx_t}{dt}=v,
\qquad
\frac{dv}{dt}=0,
\qquad
\mathbb E[v\mid x_t]=u_t(x_t).
\]
Conditioned on $x_t$, the velocity covariance is therefore
\[
\operatorname{Cov}(v\mid x_t)
=
\frac{\Sigma_{1\mid t}(x_t)}{(1-t)^2},
\]
and the corresponding second moment is
\[
\mathbb E[vv^\top\mid x_t]
=
u_t(x_t)u_t(x_t)^\top
+\frac{\Sigma_{1\mid t}(x_t)}{(1-t)^2}.
\]

Using $u_t(x_t)=\mathbb E[v\mid x_t]$ and differentiating along the interpolant paths, we obtain
\begin{equation}
\label{eq:app:testfunc_int}
\begin{aligned}
\frac{d}{dt}\int \phi(x)p_t(x)u_t(x)\,dx
&=\frac{d}{dt}\mathbb E[\phi(x_t)u_t(x_t)]\\
&=\frac{d}{dt}\mathbb E[\phi(x_t)v]\\
&=\mathbb E[vv^\top\nabla_x\phi(x_t)].
\end{aligned}
\end{equation}
Applying the conditional second-moment identity and integrating by parts gives
\begin{equation}
\label{eq:app:testfunc_rhs}
\begin{aligned}
\mathbb E[vv^\top\nabla_x\phi(x_t)]
&=\int p_t(x)
\left[
u_t(x)u_t(x)^\top
+\frac{\Sigma_{1\mid t}(x)}{(1-t)^2}
\right]\nabla_x\phi(x)\,dx\\
&=-\int\phi(x)\nabla\cdot
\bigl(p_t(x)u_t(x)u_t(x)^\top\bigr)\,dx\\
&\quad
-\frac{1}{(1-t)^2}
\int\phi(x)\nabla\cdot
\bigl(p_t(x)\Sigma_{1\mid t}(x)\bigr)\,dx.
\end{aligned}
\end{equation}
The left-hand side of Eq.~\ref{eq:app:testfunc_int} can also be written as
\begin{equation}
\label{eq:app:testfunc_lhs}
\frac{d}{dt}\int\phi(x)p_t(x)u_t(x)\,dx
=
\int\phi(x)\partial_t[p_t(x)u_t(x)]\,dx.
\end{equation}
Combining
Eqs.~\ref{eq:app:testfunc_int}--\ref{eq:app:testfunc_lhs} yields
\begin{equation}
\label{eq:app:testfunc_concl}
\begin{aligned}
&\partial_t[p_t(x)u_t(x)]
+\nabla\cdot\bigl(p_t(x)u_t(x)u_t(x)^\top\bigr)
+\frac{1}{(1-t)^2}
\nabla\cdot\bigl(p_t(x)\Sigma_{1\mid t}(x)\bigr)
=0.
\end{aligned}
\end{equation}

We next express the first two terms in terms of the acceleration $a_t(x)$. Using the continuity equation
\[
\partial_t p_t(x)+\nabla\cdot(p_t(x)u_t(x))=0,
\]
the product rule gives
\begin{align*}
&\partial_t[p_t(x)u_t(x)]
+\nabla\cdot\bigl(p_t(x)u_t(x)u_t(x)^\top\bigr)\\
&\quad
=p_t(x)\bigl(\partial_tu_t(x)+J_xu_t(x)u_t(x)\bigr)
+u_t(x)\bigl(\partial_tp_t(x)+\nabla\cdot(p_t(x)u_t(x))\bigr)\\
&\quad
=p_t(x)a_t(x).
\end{align*}
Substituting this identity into Eq.~\ref{eq:app:testfunc_concl} and dividing by $p_t(x)$ at points where $p_t(x)>0$, we obtain
\begin{align*}
a_t(x)
&=-\frac{1}{p_t(x)(1-t)^2}
\nabla\cdot\bigl(p_t(x)\Sigma_{1\mid t}(x)\bigr)\\
&=-\frac{1}{(1-t)^2}
\left[
\nabla\cdot\Sigma_{1\mid t}(x)
+\Sigma_{1\mid t}(x)\nabla\log p_t(x)
\right].
\end{align*}
Finally, substituting this expression into
Eq.~\ref{eq:cov_subsistute} with $A_t(x_t)=\Sigma_{1\mid t}(x_t)$ yields
\[
dx_t
=
\left[
u_t(x_t)-\frac{g_t^2}{2}(1-t)^2a_t(x_t)
\right]dt
+g_t\Sigma_{1\mid t}(x_t)^{1/2}dW_t,
\]
which proves the claim.
\end{proof}

%% file: iclr2027_conference.bib
@inproceedings{
lipman2023flowmatching,
title={Flow Matching for Generative Modeling},
author={Yaron Lipman and Ricky T. Q. Chen and Heli Ben-Hamu and Maximilian Nickel and Matthew Le},
booktitle={The Eleventh International Conference on Learning Representations },
year={2023},
}

@inproceedings{
esser2024sd3,
title={Scaling Rectified Flow Transformers for High-Resolution Image Synthesis},
author={Patrick Esser and Sumith Kulal and Andreas Blattmann and Rahim Entezari and Jonas M{\"u}ller and Harry Saini and Yam Levi and Dominik Lorenz and Axel Sauer and Frederic Boesel and Dustin Podell and Tim Dockhorn and Zion English and Robin Rombach},
booktitle={Forty-first International Conference on Machine Learning},
year={2024},
}

@inproceedings{kim2025das,
 author = {Kim, Sunwoo and Kim, Minkyu and Park, Dongmin},
 booktitle = {International Conference on Learning Representations},
 pages = {87238--87272},
 title = {Test-time Alignment of Diffusion Models without Reward Over-optimization},
 volume = {2025},
 year = {2025}
}

@inproceedings{
singhal2025fksteer,
title={A General Framework for Inference-time Scaling and Steering of Diffusion Models},
author={Raghav Singhal and Zachary Horvitz and Ryan Teehan and Mengye Ren and Zhou Yu and Kathleen McKeown and Rajesh Ranganath},
booktitle={Forty-second International Conference on Machine Learning},
year={2025},
}

@inproceedings{kim2025rbf,
 author = {Kim, Jaihoon and Yoon, Taehoon and Hwang, Jisung and Sung, Minhyuk},
 booktitle = {Advances in Neural Information Processing Systems},
 pages = {30830--30864},
 title = {Inference-Time Scaling for Flow Models via Stochastic Generation and Rollover Budget Forcing},
 volume = {38, Main Conference},
 year = {2025}
}

@article{albergo2025stochasticInterpolant,
  author  = {Michael Albergo and Nicholas M. Boffi and Eric Vanden-Eijnden},
  title   = {Stochastic Interpolants: A Unifying Framework for Flows and Diffusions},
  journal = {Journal of Machine Learning Research},
  year    = {2025},
  volume  = {26},
  number  = {209},
  pages   = {1--80}
}

@article{uehara2025rewardAlign,
  title={Inference-time alignment in diffusion models with reward-guided generation: Tutorial and review},
  author={Uehara, Masatoshi and Zhao, Yulai and Wang, Chenyu and Li, Xiner and Regev, Aviv and Levine, Sergey and Biancalani, Tommaso},
  journal={arXiv preprint arXiv:2501.09685},
  year={2025}
}

@inproceedings{
li2025svdd,
title={Derivative-Free Guidance in Continuous and Discrete Diffusion Models with Soft Value-based Decoding},
author={Xiner Li and Yulai Zhao and Chenyu Wang and Gabriele Scalia and G{\"o}kcen Eraslan and Surag Nair and Tommaso Biancalani and Shuiwang Ji and Aviv Regev and Sergey Levine and Masatoshi Uehara},
booktitle={The Thirty-ninth Annual Conference on Neural Information Processing Systems},
year={2025}
}

@inproceedings{
holderrieth2026diamondmap,
title={Diamond Maps: Efficient Reward Alignment via Stochastic Flow Maps},
author={Peter Holderrieth and Douglas Chen and Luca Eyring and Ishin Shah and Giri Anantharaman and Yutong He and Zeynep Akata and Tommi Jaakkola and Nicholas Matthew Boffi and Max Simchowitz},
booktitle={Forty-third International Conference on Machine Learning},
year={2026}
}

@article{akhtar2026lanczos,
  title={The Value of Covariance Matching in Gaussian DDPMs and the Lanczos Sampler},
  author={Akhtar, Md Sahil and Gadarri, Aymane El and Farias, Vivek F and Jozefiak, Adam D},
  journal={arXiv preprint arXiv:2605.22723},
  year={2026}
}

@inproceedings{
chung2023dps,
title={Diffusion Posterior Sampling for General Noisy Inverse Problems},
author={Hyungjin Chung and Jeongsol Kim and Michael Thompson Mccann and Marc Louis Klasky and Jong Chul Ye},
booktitle={The Eleventh International Conference on Learning Representations },
year={2023},
}

@inproceedings{
schuhmann2022aesthetic,
title={{LAION}-5B: An open large-scale dataset for training next generation image-text models},
author={Christoph Schuhmann and Romain Beaumont and Richard Vencu and Cade W Gordon and Ross Wightman and Mehdi Cherti and Theo Coombes and Aarush Katta and Clayton Mullis and Mitchell Wortsman and Patrick Schramowski and Srivatsa R Kundurthy and Katherine Crowson and Ludwig Schmidt and Robert Kaczmarczyk and Jenia Jitsev},
booktitle={Thirty-sixth Conference on Neural Information Processing Systems Datasets and Benchmarks Track},
year={2022},
}

@inproceedings{
xu2023imagereward,
title={ImageReward: Learning and Evaluating Human Preferences for Text-to-Image Generation},
author={Jiazheng Xu and Xiao Liu and Yuchen Wu and Yuxuan Tong and Qinkai Li and Ming Ding and Jie Tang and Yuxiao Dong},
booktitle={Thirty-seventh Conference on Neural Information Processing Systems},
year={2023}
}

@misc{BlackForestLabs2024FLUX1,
  author = {{Black Forest Labs}},
  title = {{Announcing Black Forest Labs}},
  howpublished = {{Blog post on Black Forest Labs website}},
  month = aug,
  year = 2024,
  url = {https://blackforestlabs.ai/announcing-black-forest-labs/},
  note = {Accessed: 2025-05-14}
}

@inproceedings{
kirstain2023pickscore,
title={Pick-a-Pic: An Open Dataset of User Preferences for Text-to-Image Generation},
author={Yuval Kirstain and Adam Polyak and Uriel Singer and Shahbuland Matiana and Joe Penna and Omer Levy},
booktitle={Thirty-seventh Conference on Neural Information Processing Systems},
year={2023}
}

@inproceedings{
ghosh2023geneval,
title={GenEval: An object-focused framework for evaluating text-to-image alignment},
author={Dhruba Ghosh and Hannaneh Hajishirzi and Ludwig Schmidt},
booktitle={Thirty-seventh Conference on Neural Information Processing Systems Datasets and Benchmarks Track},
year={2023}
}

@inproceedings{
park2025ogbench,
title={{OGB}ench: Benchmarking Offline Goal-Conditioned {RL}},
author={Seohong Park and Kevin Frans and Benjamin Eysenbach and Sergey Levine},
booktitle={The Thirteenth International Conference on Learning Representations},
year={2025}
}

@article{zhou2026qgf,
  title={Test-Time Gradient Guidance of Flow Policies in Reinforcement Learning},
  author={Zhou, Zhiyuan and Peng, Andy and Xu, Charles and Li, Qiyang and Springenberg, Tobias and Frans, Kevin and Levine, Sergey},
  journal={arXiv preprint arXiv:2606.11087},
  year={2026}
}

@article{schioppa2026covarianceSampling,
  title={Covariance-aware sampling for Diffusion Models},
  author={Schioppa, Andrea and Salimans, Tim},
  journal={arXiv preprint arXiv:2605.13910},
  year={2026}
}

@article{cha2026fds,
  title={Training-free refinement of flow matching with divergence-based sampling},
  author={Cha, Yeonwoo and Yoo, Jaehoon and Kim, Semin and Park, Yunseo and Kwon, Jinhyeon and Hong, Seunghoon},
  journal={arXiv preprint arXiv:2604.04646},
  year={2026}
}

@inproceedings{
jain2025dts,
title={Diffusion Tree Sampling: Scalable inference\nobreakdash-time alignment of diffusion models},
author={Vineet Jain and Kusha Sareen and Mohammad Pedramfar and Siamak Ravanbakhsh},
booktitle={The Thirty-ninth Annual Conference on Neural Information Processing Systems},
year={2025}
}

@inproceedings{
black2024ddpo,
title={Training Diffusion Models with Reinforcement Learning},
author={Kevin Black and Michael Janner and Yilun Du and Ilya Kostrikov and Sergey Levine},
booktitle={The Twelfth International Conference on Learning Representations},
year={2024}
}

@inproceedings{
pani2025tdiscreteMonteCarlo,
title={Test-Time Alignment of Discrete Diffusion Models with Sequential Monte Carlo},
author={Chinmay Pani and Zijing Ou and Yingzhen Li},
booktitle={Second Workshop on Test-Time Adaptation: Putting Updates to the Test! at ICML 2025},
year={2025}
}

@inproceedings{
song2021scorematching,
title={Score-Based Generative Modeling through Stochastic Differential Equations},
author={Yang Song and Jascha Sohl-Dickstein and Diederik P Kingma and Abhishek Kumar and Stefano Ermon and Ben Poole},
booktitle={International Conference on Learning Representations},
year={2021}
}

@inproceedings{nichol2021iddpm,
  author       = {Alexander Quinn Nichol and
                  Prafulla Dhariwal},
  editor       = {Marina Meila and
                  Tong Zhang},
  title        = {Improved Denoising Diffusion Probabilistic Models},
  booktitle    = {Proceedings of the 38th International Conference on Machine Learning,
                  {ICML} 2021, 18-24 July 2021, Virtual Event},
  series       = {Proceedings of Machine Learning Research},
  volume       = {139},
  pages        = {8162--8171},
  year         = {2021},
}

@inproceedings{
ou2025optimalcov,
title={Improving Probabilistic Diffusion Models With Optimal Diagonal Covariance Matching},
author={Zijing Ou and Mingtian Zhang and Andi Zhang and Tim Z. Xiao and Yingzhen Li and David Barber},
booktitle={The Thirteenth International Conference on Learning Representations},
year={2025},
}

@inproceedings{
manor2024posterioruq,
title={On the Posterior Distribution in Denoising: Application to Uncertainty Quantification},
author={Hila Manor and Tomer Michaeli},
booktitle={The Twelfth International Conference on Learning Representations},
year={2024}
}

@inproceedings{
chen2024loco,
title={Exploring Low-Dimensional Subspace in Diffusion Models for Controllable Image Editing},
author={Siyi Chen and Huijie Zhang and Minzhe Guo and Yifu Lu and Peng Wang and Qing Qu},
booktitle={The Thirty-eighth Annual Conference on Neural Information Processing Systems},
year={2024}
}

@inproceedings{
pi2026manifold,
title={Learning Manifold Data with Flow Matching},
author={Sophia Pi and Mingcheng Lu and Maojiang Su and Weimin Wu and Jerry Yao-Chieh Hu and Han Liu},
booktitle={Forty-third International Conference on Machine Learning},
year={2026}
}

@article{higham2001sde,
author = {Higham, Desmond J.},
title = {An Algorithmic Introduction to Numerical Simulation of Stochastic Differential Equations},
journal = {SIAM Review},
volume = {43},
number = {3},
pages = {525-546},
year = {2001}
}

@inproceedings{
kostrikov2022iql,
title={Offline Reinforcement Learning with Implicit Q-Learning},
author={Ilya Kostrikov and Ashvin Nair and Sergey Levine},
booktitle={International Conference on Learning Representations},
year={2022}
}

@inproceedings{
wu2023tds,
title={Practical and Asymptotically Exact Conditional Sampling in Diffusion Models},
author={Luhuan Wu and Brian L. Trippe and Christian A Naesseth and John Patrick Cunningham and David Blei},
booktitle={Thirty-seventh Conference on Neural Information Processing Systems},
year={2023}
}

@inproceedings{
yoon2025psisampler,
title={\${\textbackslash}Psi\$-Sampler: Initial Particle Sampling for {SMC}-Based Inference-Time Reward Alignment in Score Models},
author={TaeHoon Yoon and Yunhong Min and Kyeongmin Yeo and Minhyuk Sung},
booktitle={The Thirty-ninth Annual Conference on Neural Information Processing Systems},
year={2025}
}

@inproceedings{
oh2026paths,
title={Parallel Tempering Initial Sampling in Inference-Time Reward Alignment},
author={Myeongjun Oh and Gwangho Kim and Sungyoon Lee},
booktitle={ICML 2026 Workshop on Structured Probabilistic Inference {\&} Generative Modeling},
year={2026}
}

@inproceedings{
stanczuk2024intrinsic,
title={Diffusion Models Encode the Intrinsic Dimension of Data Manifolds},
author={Jan Pawel Stanczuk and Georgios Batzolis and Teo Deveney and Carola-Bibiane Sch{\"o}nlieb},
booktitle={Forty-first International Conference on Machine Learning},
year={2024}
}

@inproceedings{
rissanen2025freehunch,
title={Free Hunch: Denoiser Covariance Estimation for Diffusion Models Without Extra Costs},
author={Severi Rissanen and Markus Heinonen and Arno Solin},
booktitle={The Thirteenth International Conference on Learning Representations},
year={2025}
}

@inproceedings{
holderrieth2026glassflow,
title={{GLASS} Flows: Efficient Inference for Reward Alignment of Flow and Diffusion Models},
author={Peter Holderrieth and Uriel Singer and Tommi Jaakkola and Ricky T. Q. Chen and Yaron Lipman and Brian Karrer},
booktitle={The Fourteenth International Conference on Learning Representations},
year={2026}
}
